\documentclass[journal]{IEEEtran}
\usepackage[T1]{fontenc}
\usepackage{cite}
\usepackage{amsmath}
\usepackage{newtxmath}
\usepackage{dsfont}
\usepackage{graphicx}
\usepackage{booktabs}
\usepackage{tabularx}
\usepackage{algorithm}
\usepackage{algpseudocode}
\usepackage{xcolor}
\usepackage{url}

\algrenewcommand\algorithmicrequire{\textbf{Input:}}
\algrenewcommand\algorithmicensure{\textbf{Output:}}
\algrenewcommand\algorithmicindent{1em}
\algrenewcommand\algorithmiccomment[1]{\hfill$\triangleright$~#1}

\newsavebox{\figurebox}
\newcommand{\fitfigure}[1]{%
  \sbox{\figurebox}{\includegraphics{#1}}%
  \ifdim\wd\figurebox>\columnwidth
    \includegraphics[width=\columnwidth]{#1}%
  \else
    \usebox{\figurebox}%
  \fi}
\newcommand{\fitwidefigure}[1]{%
  \sbox{\figurebox}{\includegraphics{#1}}%
  \ifdim\wd\figurebox>\textwidth
    \includegraphics[width=\textwidth]{#1}%
  \else
    \usebox{\figurebox}%
  \fi}

\renewcommand{\arraystretch}{1.15}
\usepackage[hidelinks]{hyperref}
\newtheorem{theorem}{Theorem}
\newtheorem{proposition}{Proposition}

\newtheorem{lemma}{Lemma}
\newtheorem{definition}{Definition}
\newtheorem{remark}{Remark}

\begin{document}

\title{FSC-PPO: Multi-Agent Reinforcement Learning on ORCA Feasible Velocity Sets for Safe Navigation}

\author{Jialin~Ying, Guohua~Wu, and~Yihuan~Liao$^{*}$%
\thanks{The authors are with the Department of Automation, Central South University, Changsha, China (e-mail: 225189@csu.edu.cn).}%
\thanks{$^{*}$Corresponding author: Yihuan Liao.}}

\markboth{Preprint}%
{Ying \MakeLowercase{\textit{et al.}}: FSC-PPO: Multi-Agent Reinforcement Learning on ORCA Feasible Velocity Sets for Safe Navigation}

\maketitle

\begin{abstract}
In multi-agent systems such as warehouse mobile robots, drone swarms, and autonomous vehicle fleets,
agents must avoid collisions and reach their goals cooperatively using only local sensing. However,
existing safe reinforcement learning methods either rely on heuristic reward shaping, expected cost
constraints, or learned barrier functions whose safety is difficult to verify rigorously, or apply
post-hoc projection to policy outputs, introducing gradient aliasing and entropy regularization
distortion. To address these limitations, we propose Feasible-Set-Coordinate Proximal Policy Optimization
(FSC-PPO). Each agent constructs its feasible velocity set online, uses a gauge map to establish a
bijection between a fixed latent sampling space and the interior of the feasible velocity set, and
invokes a fallback mechanism when the set is degenerate or empty. This enables the
policy to sample and train directly within the feasible velocity set, so that safety is governed
structurally by the set construction. Theoretical analysis establishes problem equivalence before and
after the mapping, derives online-checkable safety criteria, and bounds the suboptimality gap of the
restricted policy class. Experiments demonstrate that FSC-PPO achieves high safety alongside superior
sample efficiency and task completion, and generalizes zero-shot to substantially larger teams.
\end{abstract}

\renewcommand{\abstractname}{Note to Practitioners}
\begin{abstract}
This work addresses cooperative multi-robot navigation in shared workspaces such as warehouse logistics
and drone formations. In engineering practice, standard reinforcement learning requires extensive tuning
of collision-penalty weights and still cannot prevent collisions during training or deployment, whereas
classical geometric collision-avoidance rules are computationally lightweight with explicit safety
conditions yet frequently stall near obstacles. The proposed method constructs a safe feasible velocity
set online from local geometric rules and lets a learned policy decide cooperative detours within this
set, preserving underlying safety while eliminating collision-reward tuning and mitigating local
deadlocks. The framework requires neither a global map nor centralized coordination: each robot operates
in a distributed, real-time manner given its known dynamics and enclosing disc radius, using only its own
state, the positions and velocities of neighbors within its sensing range, and onboard LiDAR returns. For
large-scale fleets, constructing constraints only for a fixed number of nearest neighbors keeps per-step
computation constant, enabling zero-shot deployment of policies trained on small teams. Moreover, each
robot monitors its feasible-set status and constraint violation with zero extra computational overhead
within each control cycle, providing real-time online risk awareness for safety-critical systems. The
current method applies to planar cooperative robots with disc footprints and convex one-step reachable
velocity sets; extensions to non-holonomic platforms, three-dimensional spaces, and non-cooperative
dynamic obstacles are left for future engineering development.
\end{abstract}


\section{Introduction}
\label{sec:introduction}

With rapid advances in automation, artificial intelligence, and wireless communications, multi-agent
systems are transitioning from controlled laboratories to open environments, where warehouse mobile
robots, drone swarms, and autonomous vehicle fleets play increasingly critical roles in production and
transportation. In recent years, deep reinforcement learning (DRL) has been widely adopted in this
domain, enabling agents to acquire cooperative detouring and coordination policies through environment
interaction~\cite{chen2017cadrl,fan2020distributed} and, when combined with graph neural networks, to
generalize to large-scale teams~\cite{nayak2023informarl}. However, DRL policies lack structural safety
guarantees: most existing approaches rely on reward shaping, risk-sensitive training, or heuristic
constraints~\cite{hua2025marl}, making worst-case safety difficult to certify.

Existing research on safe reinforcement learning broadly follows three pathways. The first embeds safety
into the learning objective: collision penalties~\cite{long2018towards,nayak2023informarl} and expected
cost constraints~\cite{achiam2017cpo,gu2023macpo} suppress collisions only in expectation, whereas
learned neural barrier functions~\cite{zhang2023gcbf,zhang2025gcbfplus} hinge on networks that are
difficult to verify rigorously~\cite{dawson2023survey}, and learning avoidance alongside planning incurs
high sample complexity. The second modifies actions post-hoc via optimization filters, control barrier
function quadratic programs, or safety
shields~\cite{pham2018optlayer,cheng2019end,alshiekh2018shielding,srlorca2023}, which creates a mismatch
between sampled and executed actions and introduces gradient aliasing and entropy
distortion~\cite{markgraf2025aliasing}. The third constrains the policy directly inside a convex safe set
through output mappings~\cite{tordesillas2023rayen,tabas2022gauge,stolz2024masking}, avoiding post-hoc
distortion, but existing studies are limited to single-agent systems. Consequently, there is a pressing
need for a multi-agent navigation method that combines provable safety, cooperative obstacle avoidance,
and practical training efficiency.

The core idea of this paper is to decouple safety from the learning objective by constructing a suitable
feasible velocity set as the agent's action space, allowing reinforcement learning to focus solely on
long-horizon cooperative decision-making within this set. In multi-agent systems, however, constructing
such a feasible velocity set poses three challenges: (1) the feasible velocity set varies dynamically
with neighboring agents and obstacles, and the sets of different agents are mutually coupled; (2) the
feasible velocity set may degenerate or become empty, invalidating interior mappings; and (3) individual
constraint satisfaction does not automatically imply joint collision avoidance across the entire team.

Optimal Reciprocal Collision Avoidance (ORCA)~\cite{vandenberg2011orca} provides an effective geometric
foundation: its half-plane constraints can be computed online from local observations and reciprocally
share avoidance responsibility, ensuring pairwise collision avoidance whenever agents start separated and
satisfy their respective constraints. Nevertheless, ORCA selects velocities using a fixed
preferred-velocity heuristic, which frequently stalls near obstacles, and its feasible velocity set can
still degenerate or become empty. To overcome these limitations, we propose Feasible-Set-Coordinate
Proximal Policy Optimization (FSC-PPO).
Each agent intersects its one-step reachable velocity set with the ORCA half-planes induced by
neighboring agents and obstacle returns to form its feasible velocity set. Whenever this set has nonzero
area, a parameter-free gauge map~\cite{tabas2022gauge,stolz2024masking} establishes a bijection between a
fixed latent sampling space and the interior of the feasible velocity set, enabling standard PPO to
sample and update directly on the feasible set and replacing ORCA's preferred-velocity rule with a
learned cooperative policy. When the feasible velocity set is degenerate or empty, a fallback rule
described in Section~\ref{sec:method} takes over, and each agent can monitor online whether its safety
guarantees hold.

The main contributions of this paper are threefold:
\begin{enumerate}
\item \textbf{Method.} We propose FSC-PPO for cooperative multi-agent navigation, directly treating the
time-varying, locally coupled feasible velocity set as the policy action space via a gauge-map training
pipeline coupled with a degenerate/empty-set fallback mechanism.
\item \textbf{Theory.} We prove the equivalence before and after the gauge mapping in terms of
closed-loop trajectory distributions, policy gradient updates, and optimality within the restricted
policy class; we derive online-checkable criteria for inter-agent collision avoidance and sufficient
conditions for obstacle avoidance; and we establish an upper bound on the suboptimality gap of the
restricted policy class relative to the globally optimal unconstrained-safe policy.
\item \textbf{Experiments.} We evaluate FSC-PPO across distinct dynamics benchmarks and large-scale team
scenarios, demonstrating its effectiveness in preserving safety, reducing training interactions, and
improving team-level success rates.
\end{enumerate}

The remainder of this paper is organized as follows. Section~\ref{sec:related} reviews related work,
Section~\ref{sec:problem} formulates the problem, Section~\ref{sec:method} presents FSC-PPO,
Section~\ref{sec:theory} provides the theoretical analysis, Section~\ref{sec:experiments} reports
experimental results, and Section~\ref{sec:conclusion} concludes the paper.

\section{Related Work}
\label{sec:related}

Existing reinforcement learning approaches to safety in multi-agent navigation and continuous control can
be grouped into four categories according to how constraints are enforced. Table~\ref{tab:related}
summarizes the key differences between these categories and our method.

\begin{table*}[!t]
\centering
\caption{Comparison of Related Methods for Safe Reinforcement Learning and Multi-Agent Collision Avoidance}
\label{tab:related}
\footnotesize\setlength{\tabcolsep}{6pt}
\begin{tabular}{@{}lcccc@{}}
\toprule
Category & Hard Safety Guarantee & Relies on Learned Network & Sampled = Executed Action & Multi-Agent \\
\midrule
Reward shaping / CMDP~\cite{long2018towards,nayak2023informarl,achiam2017cpo,gu2023macpo} & No & --- & Yes & Yes \\
Learned barrier functions~\cite{qin2021mdbc,zhang2023gcbf,zhang2025gcbfplus,zhang2025dgppo} & Conditional & Yes & Yes & Yes \\
Post-hoc projection / shielding~\cite{alshiekh2018shielding,cheng2019end,vinod2022filtered,srlorca2023} & Output-safe & No & No & Partial \\
Output mapping (single-agent)~\cite{tordesillas2023rayen,tabas2022gauge,stolz2024masking} & Yes & No & Yes & No \\
FSC-PPO (Ours) & Conditional & No & Yes & Yes \\
\bottomrule
\end{tabular}
\end{table*}

\subsection{Reward Shaping and Expected Cost Constraints}

Deep reinforcement learning maximizes cumulative returns through environment interaction, enabling
long-horizon detouring and multi-agent coordination. Early works such as CADRL~\cite{chen2017cadrl} and
GA3C-CADRL~\cite{everett2018ga3c} learn value functions or policies from local relative states and employ
recurrent networks to handle variable numbers of neighbors, while
Long~\textit{et al.}~\cite{long2018towards} apply proximal policy optimization (PPO) directly to LiDAR
measurements for distributed obstacle avoidance. Building on centralized training with decentralized
execution (CTDE)~\cite{yu2022mappo} and graph neural networks, InforMARL~\cite{nayak2023informarl}
aggregates local graph features over arbitrary numbers of neighbors and obstacles so that policies
trained on small teams generalize to larger swarms; RL-RVO~\cite{han2022rlrvo} encodes reciprocal
velocity obstacle information into observation features and reward-shaping terms to guide avoidance. To
formulate safety explicitly, another line of work casts the problem as a constrained Markov decision
process (CMDP), defining collisions as a cost function and solving it via constrained policy optimization
(CPO)~\cite{achiam2017cpo} or Lagrangian multiplier methods such as MACPO~\cite{gu2023macpo}.

Both families embed safety into the optimization objective or expected constraints; consequently,
collision avoidance holds only as a soft trade-off or in expectation, collisions remain unavoidable
during training, and deployment safety depends on training quality. Moreover, penalty weights or
Lagrangian multipliers require problem-specific tuning: values that are too small lead agents to ignore
collision risks, whereas overly large values induce conservative behavior that degrades team arrival
rates.

\subsection{Learned Barrier Functions}

Recent works combine control barrier function (CBF) theory~\cite{ames2019cbf} with policy learning to
jointly train distributed safety certificates and controllers. Qin~\textit{et al.}~\cite{qin2021mdbc}
simultaneously learn decentralized neural barrier certificates and control policies for each agent.
GCBF~\cite{zhang2023gcbf} and GCBF+~\cite{zhang2025gcbfplus} introduce graph control barrier functions
and lookahead safety labeling to handle variable numbers of agents and LiDAR point clouds.
DGPPO~\cite{zhang2025dgppo} further integrates discrete-time graph CBF constraints with PPO to maximize
task return while satisfying learned barrier conditions.

Theoretical safety guarantees in this paradigm rely on the learned neural network satisfying the barrier
inequalities everywhere across the continuous high-dimensional state space. However, formal global
verification of neural networks remains challenging~\cite{dawson2023survey,zhang2025gcbfplus}.
Furthermore, requiring the agent to learn safety boundaries and long-horizon planning concurrently
results in significant training overhead.

\subsection{Post-Hoc Safety Filtering}

When a safe set can be computed online, unsafe actions can be corrected after policy sampling. In
geometric multi-agent collision avoidance, velocity obstacles (VO) and reciprocal velocity obstacles
(RVO)~\cite{vandenberg2008rvo} characterize collision conditions in velocity space and share avoidance
responsibility between interacting agents. ORCA~\cite{vandenberg2011orca} linearizes these conditions
into half-plane intersections, and has been extended to acceleration-constrained systems
(AVO)~\cite{vandenberg2011avo} and non-holonomic robots~\cite{alonsomora2013nhorca}. Pure geometric
methods are computationally lightweight with explicit safety conditions, but they rely on fixed
goal-directed preferred velocities and lack long-horizon coordination, making them prone to deadlocks.
ALAN~\cite{godoy2018alan} selects preferred velocities from a finite candidate set via online learning
for ORCA execution, yet the discrete action set limits maneuverability.

In continuous reinforcement learning, Krasowski~\textit{et al.}~\cite{krasowski2023provably} classify
provably safe action constraints into action replacement, action projection, and action masking.
Rule-based switching~\cite{fan2020distributed} and shields~\cite{alshiekh2018shielding} replace the
policy output with a conservative safety controller under imminent danger, whereas CBF quadratic
programs~\cite{wang2017safety,cheng2019end}, differentiable optimization layers such as
OptLayer~\cite{pham2018optlayer}, multi-agent convex optimization filters~\cite{vinod2022filtered}, and
SRL-ORCA~\cite{srlorca2023} project the policy output onto the nearest safe action. Although post-hoc
correction ensures that executed actions are safe, the policy continues to sample in an unconstrained
space, creating a mismatch between sampled and executed actions. As shown by
Markgraf~\textit{et al.}~\cite{markgraf2025aliasing}, many distinct actions outside the safe set are
projected onto the same boundary point, causing gradient aliasing and impeding policy updates; if entropy
regularization is still computed over the pre-projection distribution, it further drives probability mass
outside the safe set.

\subsection{Safe-Set Reparameterization and Continuous Action Masking}

To eliminate the distribution and gradient distortion caused by post-hoc correction, recent studies
reparameterize the policy distribution directly onto the interior of the safe set via output mappings.
Action mapping~\cite{actionmapping2024} pre-trains a generator network to produce feasible actions and
optimizes the policy in its latent space, though the learned generator cannot strictly eliminate boundary
approximation errors. For parameter-free analytical mappings, RAYEN~\cite{tordesillas2023rayen} scales
network outputs along rays from an interior point to satisfy fixed, known convex constraints; Tabas and
Zhang~\cite{tabas2022gauge} employ a parameter-free gauge map to biject a hypercube onto the interior of
a safe polytope derived from power-system models; and Stolz~\textit{et al.}~\cite{stolz2024masking}
formalize continuous action masking for state-dependent convex sets, combining parameter-free interior
mappings with stochastic policy gradient updates.

However, existing parameter-free output mapping and continuous action masking methods target single-agent
systems whose safe sets depend solely on the agent's own state or known static environments and are
assumed to always have a nonempty interior. In cooperative multi-agent navigation, each agent's feasible
velocity set evolves dynamically in a coupled manner with neighboring agents and local LiDAR returns, may
degenerate or become empty under acceleration limits, and introduces conservatism through local
reciprocal constraints. In this paper, we directly adopt the intersection of distributed ORCA half-planes
and the one-step reachable velocity set as the policy action space, combine a gauge map with a
degenerate/empty-set fallback mechanism for multi-agent policy optimization inside the safe set, and
theoretically establish problem equivalence, continuous-time safety criteria, and a global suboptimality
upper bound.

\section{Problem Formulation}
\label{sec:problem}

Consider a team of $N$ planar agents indexed by $\mathcal{N}=\{1,\dots,N\}$, each enclosed by a disc of
radius $r$. Time is discretized with step size $\Delta t$ at instants $t_k=k\Delta t$. At step $k$, agent
$i$ is located at position $\boldsymbol{p}_{i,k}\in\mathbb{R}^2$ with goal position $\boldsymbol{g}_i$,
and is considered to have reached its goal when $\|\boldsymbol{p}_{i,k}-\boldsymbol{g}_i\|\le\epsilon$.
The agent dynamics are known, with state $\boldsymbol{x}_{i,k}$ evolving according to
\begin{equation}
\boldsymbol{x}_{i,k+1}=f(\boldsymbol{x}_{i,k},\boldsymbol{a}_{i,k}),\qquad \boldsymbol{a}_{i,k}\in\mathcal{A}=[-\bar a,\bar a]^2,
\label{eq:1}
\end{equation}
where $f$ is the state transition function, $\boldsymbol{a}_{i,k}$ is the control action, and
$\bar a$ is the per-component magnitude bound. Let $\ell\ge 0$ denote the integer dynamics delay in steps
between the control input and the resulting position update, let
$\boldsymbol{q}_{i,k}=\boldsymbol{p}_{i,k+\ell}$ be the displacement origin for the decision made at step
$k$ as detailed in Section~\ref{sec:method-dynamics}, and let $\bar d$ denote the maximum displacement of
an agent within a single step $\Delta t$.

The environment contains static obstacles at unknown locations, occupying region $\mathcal{O}$ with
boundary $\partial\mathcal{O}$. Each agent obtains only local observations within sensing radius $R$,
consisting of the relative states of neighboring teammates and surface points returned by an $n_r$-ray
LiDAR, and constructs collision-avoidance constraints symmetrically with all neighbors within range $R$.
Let $\tau>0$ be the ORCA time horizon~\cite{vandenberg2011orca}, $\varepsilon_a>0$ be the inter-agent
safety margin used to absorb boundary numerical errors, and $R_a=2r+\varepsilon_a$ be the combined safety
radius. The time step and sensing radius satisfy
\begin{equation}
\Delta t\le\tau,\qquad R\ge R_a+2(\ell+1)\bar d,
\label{eq:sensing-cond}
\end{equation}
meaning that a single step does not exceed the collision-avoidance lookahead horizon, and the sensing
range covers any neighboring agent that could enter the combined safety radius during one actuation
cycle.

Let $\mathcal{L}_i$ denote the set of LiDAR return points selected as in Section~\ref{sec:construction}
for obstacle constraints, $\varepsilon_o>0$ be the equivalent disc radius assigned to each return point,
and $\rho_o=r+\varepsilon_o$ be the return-point safety distance. Denoting by $\bar{\mathcal{D}}(\boldsymbol{q}_{i,k},\ r+\bar d)$ the closed
disc centered at $\boldsymbol{q}_{i,k}$ with radius $r+\bar d$, we define the obstacle boundary segment
$\Gamma_i$ potentially reachable by agent $i$ in one step and the critical point-cloud spacing
$\Delta^\star$ as
\begin{equation}
\Gamma_i=\partial\mathcal{O}\cap\bar{\mathcal{D}}(\boldsymbol{q}_{i,k},\ r+\bar d),\qquad \Delta^\star=2\sqrt{\varepsilon_o(2r+\varepsilon_o)}.
\label{eq:gamma}
\end{equation}
To ensure that discrete return points adequately represent the local obstacle contour, the return-point
set $\mathcal{L}_i$ satisfies the following boundary-coverage sufficient conditions for every agent $i$
at every time step $t_k$:
\begin{equation}
\begin{aligned}
\text{(i)}\quad & \forall\,\boldsymbol{o}\in\mathcal{L}_i,\ \|\boldsymbol{q}_{i,k}-\boldsymbol{o}\|>\rho_o;\\
\text{(ii)}\quad & \forall\,\boldsymbol{y}\in\Gamma_i,\ \exists\,\boldsymbol{o}\in\mathcal{L}_i:\|\boldsymbol{y}-\boldsymbol{o}\|\le\varepsilon_o,\ \text{or}\\
& \boldsymbol{y}\in[\boldsymbol{o},\boldsymbol{o}']\subseteq\partial\mathcal{O}\ \big(\boldsymbol{o},\boldsymbol{o}'\in\mathcal{L}_i,\ \|\boldsymbol{o}-\boldsymbol{o}'\|\le\Delta^\star\big).
\end{aligned}
\label{eq:lidar-cond}
\end{equation}

At the initial time $t_0=0$, all agents start at rest and satisfy the initial separation condition
\begin{equation}
\|\boldsymbol{p}_{i,0}-\boldsymbol{p}_{j,0}\|\ge R_a\ (\forall\,i\neq j),\qquad \operatorname{dist}(\boldsymbol{p}_{i,0},\mathcal{O})\ge r\ (\forall\,i).
\label{eq:init-cond}
\end{equation}

All agents execute a parameter-shared decentralized policy
$\pi_\theta(\boldsymbol{a}_{i,k}\mid\boldsymbol{o}_{i,\le k})$, where $\boldsymbol{o}_{i,\le k}$ is the
local observation history of agent $i$ up to time $t_k$. At each step, the team receives a task reward
$r_k$ consisting solely of a control-tracking cost and a goal-reaching reward~\cite{zhang2025gcbfplus},
without any collision-avoidance penalty:
\begin{equation}
\begin{aligned}
r_k=\frac1N\sum_{i\in\mathcal{N}}\Big(&-\frac{\lambda_{\mathrm{nom}}}{2}\,\big\|\boldsymbol{a}_{i,k}-\boldsymbol{a}^{\mathrm{nom}}_{i,k}\big\|^2\\
&+\lambda_{\mathrm{goal}}\,\mathds{1}\big[\|\boldsymbol{p}_{i,k+1}-\boldsymbol{g}_i\|\le\epsilon\big]\Big),
\end{aligned}
\label{eq:28}
\end{equation}
where $\boldsymbol{a}^{\mathrm{nom}}_{i,k}$ is the output of a goal-seeking nominal controller that
ignores obstacles, $\lambda_{\mathrm{nom}},\lambda_{\mathrm{goal}}>0$ are weighting coefficients, and
$\mathds{1}[\cdot]$ is the indicator function. Let $\boldsymbol{p}_i(t)$ denote the continuous-time trajectory of agent $i$, linearly interpolated
between consecutive discrete positions; a collision occurs whenever
$\|\boldsymbol{p}_i(t)-\boldsymbol{p}_j(t)\|<2r$ for some $i\neq j$ or
$\operatorname{dist}\big(\boldsymbol{p}_i(t),\mathcal{O}\big)<r$ at any time $t\ge 0$. Accordingly, we
solve the following constrained multi-agent safe navigation optimization problem:
\begin{equation}
\begin{aligned}
\max_\theta\quad & J(\theta)=\mathbb{E}_{\pi_\theta}\Big[\sum_{k=0}^{T-1}\gamma^k r_k\Big] \\
\text{s.t.}\quad & \boldsymbol{x}_{i,k+1}=f(\boldsymbol{x}_{i,k},\boldsymbol{a}_{i,k}),\quad \boldsymbol{a}_{i,k}\in\mathcal{A}, \\
& \|\boldsymbol{p}_i(t)-\boldsymbol{p}_j(t)\|\ge 2r,\quad \forall\, i\neq j,\ \forall\, t\ge 0, \\
& \operatorname{dist}\big(\boldsymbol{p}_i(t),\mathcal{O}\big)\ge r,\quad \forall\, i,\ \forall\, t\ge 0,
\end{aligned}
\label{eq:3}
\end{equation}
where $T$ is the episode horizon and $\gamma\in(0,1)$ is the discount factor. The core difficulty
of~\eqref{eq:3} lies in guaranteeing that the continuous-time trajectories of all agents satisfy the hard
collision-avoidance constraints while each agent acts decentrally based solely on local observations.

\section{FSC-PPO}
\label{sec:method}

\begin{figure}[!t]
\centering
\includegraphics[width=215bp]{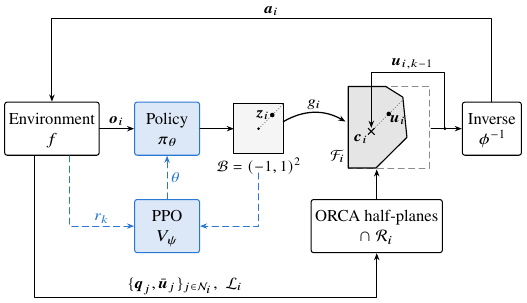}
\caption{Per-step workflow of FSC-PPO. Solid and dashed lines denote execution and training, respectively. Blue blocks have learnable parameters.}
\label{fig:2}
\end{figure}

To satisfy the continuous-time collision-avoidance constraints in optimization problem~\eqref{eq:3},
FSC-PPO constructs a feasible velocity set for each agent at every time step, maps the policy output to a
control velocity inside this set via a gauge map, and inverts the known dynamics to obtain and apply the
control input. The overall workflow is illustrated in Fig.~\ref{fig:2} and summarized in
Algorithm~\ref{alg:1}.

\subsection{Control Velocity and One-Step Reachable Velocity Set}
\label{sec:method-dynamics}

For agent $i$ governed by dynamics~\eqref{eq:1}, define the control velocity as
\begin{equation}
\boldsymbol{u}_{i,k}=\phi(\boldsymbol{x}_{i,k},\boldsymbol{a}_{i,k}) = \frac{P\boldsymbol{x}_{i,k+\ell+1}-P\boldsymbol{x}_{i,k+\ell}}{\Delta t},
\label{eq:7}
\end{equation}
where $P\boldsymbol{x}_{i,k}$ extracts the position component of state $\boldsymbol{x}_{i,k}$, and the
integer delay $\ell \ge 0$ is determined by the system dynamics. In particular, define the zero-action
velocity as $\bar{\boldsymbol{u}}_i=\phi(\boldsymbol{x}_i,\boldsymbol{0})$. Setting the displacement
origin to $\boldsymbol{q}_{i,k}=P\boldsymbol{x}_{i,k+\ell}$, we obtain
\begin{equation}
\boldsymbol{p}_{i,k+\ell+1}=\boldsymbol{q}_{i,k}+\Delta t\,\boldsymbol{u}_{i,k},\qquad \boldsymbol{q}_{i,k}=\boldsymbol{p}_{i,k+\ell}.
\label{eq:8}
\end{equation}

\begin{definition}[One-Step Reachable Velocity Set]
\label{def:reachable}
The one-step reachable velocity set of agent $i$ at state $\boldsymbol{x}_i$ is defined as
\begin{equation}
\mathcal{R}_i=\{\phi(\boldsymbol{x}_i,\boldsymbol{a}):\boldsymbol{a}\in\mathcal{A}\},
\label{eq:9}
\end{equation}
with the corresponding maximum one-step displacement
$\bar d=\Delta t\max_{\boldsymbol{u}\in\mathcal{R}_i}\|\boldsymbol{u}\|$.
\end{definition}

We consider known dynamical systems whose one-step reachable velocity set $\mathcal{R}_i$ is a convex
polygon. By~\eqref{eq:9}, for every $\boldsymbol{u}\in\mathcal{R}_i$, there exists a control input
$\boldsymbol{a}\in\mathcal{A}$ such that $\phi(\boldsymbol{x}_i,\boldsymbol{a})=\boldsymbol{u}$, with the
inverse map denoted by $\boldsymbol{a}=\phi^{-1}(\boldsymbol{u})$. The explicit state updates, reachable
velocity bounds, and inverse control formulas for the single-integrator and double-integrator dynamics,
with $\ell=0$ and $\ell=1$, respectively, are provided in Appendix~\ref{app:dynamics}.

\subsection{Construction of the Feasible Velocity Set}
\label{sec:construction}

\subsubsection{Neighbor Constraints}
Let $\mathcal{N}_i$ denote the set of other agents within sensing radius $R$ of agent $i$. Following
Optimal Reciprocal Collision Avoidance (ORCA)~\cite{vandenberg2011orca}, for each $j\in\mathcal{N}_i$, we
define the velocity obstacle over time horizon $\tau$ as
\begin{equation}
\mathrm{VO}_{i|j}=\big\{\boldsymbol{v}:\ \exists\,t\in[0,\tau],\ t\boldsymbol{v}\in\mathcal{D}\big(\boldsymbol{q}_j-\boldsymbol{q}_i,\ R_a\big)\big\},
\label{eq:10}
\end{equation}
where $\mathcal{D}(\boldsymbol{q}_j-\boldsymbol{q}_i,\ R_a)$ is the open disc centered at the relative
displacement origin with combined safety radius $R_a=2r+\varepsilon_a$. Equation~\eqref{eq:10} specifies
that if the relative velocity of $i$ with respect to $j$ enters $\mathrm{VO}_{i|j}$, the two agents will
intrude within the combined safety radius within time $\tau$. As shown in Fig.~\ref{fig:3}(a),
$\mathrm{VO}_{i|j}$ is a truncated cone with apex at the origin, capped by the disc
$\mathcal{D}\big((\boldsymbol{q}_j-\boldsymbol{q}_i)/\tau,\ (2r+\varepsilon_a)/\tau\big)$.

Taking the zero-action velocities $\bar{\boldsymbol{u}}_i,\bar{\boldsymbol{u}}_j$ as reference
velocities, let $\boldsymbol{y}_{ij}$ be the point on the boundary of $\mathrm{VO}_{i|j}$ closest to the
relative reference velocity $\bar{\boldsymbol{u}}_i-\bar{\boldsymbol{u}}_j$, define
\begin{equation}
\boldsymbol{w}_{ij}=\boldsymbol{y}_{ij}-(\bar{\boldsymbol{u}}_i-\bar{\boldsymbol{u}}_j),
\label{eq:11}
\end{equation}
and let $\boldsymbol{n}_{ij}$ be the outward unit normal of $\mathrm{VO}_{i|j}$ at $\boldsymbol{y}_{ij}$.
The ORCA half-plane constraint imposed by neighbor $j$ on agent $i$ is defined as
\begin{equation}
\mathcal{H}_{i|j}=\big\{\boldsymbol{u}:\ \boldsymbol{n}_{ij}\cdot\big(\boldsymbol{u}-\bar{\boldsymbol{u}}_i-\tfrac12\boldsymbol{w}_{ij}\big)\ge 0\big\}.
\label{eq:12}
\end{equation}
The factor $\tfrac12$ indicates that both interacting agents share the avoidance effort equally: when the
two agents start separated and select constant velocities in $\mathcal{H}_{i|j}$ and $\mathcal{H}_{j|i}$,
respectively, their separation remains at least $R_a$ over horizon $\tau$~\cite{vandenberg2011orca}. In
the special case where the displacement origins are separated by no more than $R_a$, the time horizon is
reduced from $\tau$ to $\Delta t$ to enforce separation within a single step~\cite{rvo2library}.

\subsubsection{Obstacle Constraints}
The LiDAR return-point set $\mathcal{L}_i$ consists of the $n_o$ closest return points from the current
scan together with return points retained from the preceding $H-1$ scans, with new points within a
deduplication threshold of existing points discarded, thereby completing local obstacle contours across
consecutive scans despite a finite number of rays.

Each return point $\boldsymbol{o}\in\mathcal{L}_i$ is treated as a static disc of radius $\varepsilon_o$
centered at $\boldsymbol{o}$ with zero reference velocity. Since agent $i$ bears full avoidance
responsibility with factor $1$, the corresponding half-plane constraint is
\begin{equation}
\mathcal{H}_{i|o}=\big\{\boldsymbol{u}:\ \boldsymbol{n}_{io}\cdot\big(\boldsymbol{u}-\bar{\boldsymbol{u}}_i-\boldsymbol{w}_{io}\big)\ge 0\big\},
\label{eq:13}
\end{equation}
where $\boldsymbol{n}_{io}$ and $\boldsymbol{w}_{io}$ are computed analogously to~\eqref{eq:11} for the
velocity obstacle of the static disc.

\subsubsection{Feasible Velocity Set}
Since $\mathcal{R}_i$ is a convex polygon, it can be expressed as a system of linear inequalities
$\mathcal{R}_i=\{\boldsymbol{u}_i \mid \boldsymbol{E}_i^R \boldsymbol{u}_i \ge \boldsymbol{b}_i^R\}$. In particular, when the control velocity has independent componentwise bounds
$\boldsymbol{u}_i^{\min},\boldsymbol{u}_i^{\max}$, as in the single- and double-integrator models in
Appendix~\ref{app:dynamics},
\begin{equation}
\boldsymbol{E}^{R}_i=\begin{bmatrix}\boldsymbol{I}_2\\-\boldsymbol{I}_2\end{bmatrix},\qquad
\boldsymbol{b}^{R}_i=\begin{bmatrix}\boldsymbol{u}_i^{\min}\\-\boldsymbol{u}_i^{\max}\end{bmatrix},
\label{eq:14}
\end{equation}
where $\boldsymbol{I}_2$ is the $2\times 2$ identity matrix.

\begin{figure}[!t]
\centering
\includegraphics[width=210bp]{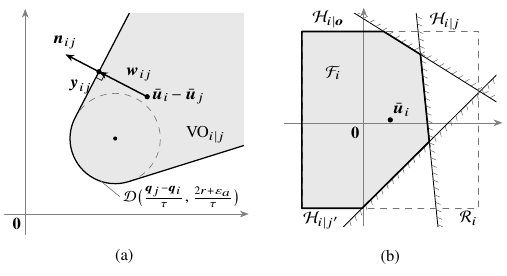}
\caption{Construction of ORCA half-planes and the feasible velocity set.}
\label{fig:3}
\end{figure}

Writing $\mathcal{N}_i=\{j_1,\dots,j_{m_i}\}$ with $m_i=|\mathcal{N}_i|$ and
$\mathcal{L}_i=\{\boldsymbol{o}_1,\dots,\boldsymbol{o}_{l_i}\}$ with $l_i=|\mathcal{L}_i|$, we define the
feasible velocity set of agent $i$, illustrated in Fig.~\ref{fig:3}(b), as
\begin{equation}
\begin{gathered}
\mathcal{F}_i=\mathcal{R}_i\ \cap\bigcap_{j\in\mathcal{N}_i}\mathcal{H}_{i|j}\ \cap\bigcap_{\boldsymbol{o}\in\mathcal{L}_i}\mathcal{H}_{i|o}
=\{\boldsymbol{u}:\ \boldsymbol{E}_i\boldsymbol{u}\ge\boldsymbol{b}_i\},\\[2pt]
\boldsymbol{E}_i=\begin{bmatrix}\boldsymbol{E}^{R}_i\\ \boldsymbol{n}_{ij_1}^{\mathsf T}\\ \vdots\\ \boldsymbol{n}_{ij_{m_i}}^{\mathsf T}\\ \boldsymbol{n}_{i\boldsymbol{o}_1}^{\mathsf T}\\ \vdots\\ \boldsymbol{n}_{i\boldsymbol{o}_{l_i}}^{\mathsf T}\end{bmatrix},\quad
\boldsymbol{b}_i=\begin{bmatrix}\boldsymbol{b}^{R}_i\\ \boldsymbol{n}_{ij_1}\cdot(\bar{\boldsymbol{u}}_i+\tfrac12\boldsymbol{w}_{ij_1})\\ \vdots\\ \boldsymbol{n}_{ij_{m_i}}\cdot(\bar{\boldsymbol{u}}_i+\tfrac12\boldsymbol{w}_{ij_{m_i}})\\ \boldsymbol{n}_{i\boldsymbol{o}_1}\cdot(\bar{\boldsymbol{u}}_i+\boldsymbol{w}_{i\boldsymbol{o}_1})\\ \vdots\\ \boldsymbol{n}_{i\boldsymbol{o}_{l_i}}\cdot(\bar{\boldsymbol{u}}_i+\boldsymbol{w}_{i\boldsymbol{o}_{l_i}})\end{bmatrix}.
\end{gathered}
\label{eq:15}
\end{equation}

By construction, $\mathcal{F}_i$ is a convex polygon depending solely on agent $i$'s own state, the
positions and velocities of neighbors within sensing radius $R$, and its own LiDAR returns, enabling
fully distributed computation. It comprises $4+m_i+l_i$ linear constraints with complexity
$O((4+m_i+l_i)^2)$. For large-scale teams, constructing constraints only for the $M$ nearest neighbors
keeps the constraint count independent of team size $N$.

\subsection{Gauge Map}
\label{sec:gauge}

To facilitate policy optimization, FSC-PPO outputs a latent coordinate
$\boldsymbol{z}_i \in \mathcal{B}=(-1,1)^2$ in the open unit square and maps it onto the convex polygon
$\mathcal{F}_i$ via a gauge map $g_i: \mathcal{B} \rightarrow \mathcal{F}_i$~\cite{tabas2022gauge}.

We first determine an interior center $\boldsymbol{c}_i\in\operatorname{int}\mathcal{F}_i$: shrinking
every edge of $\mathcal{F}_i$ inward by $\varepsilon_c$ yields
$\mathcal{F}_i^{\varepsilon}=\{\boldsymbol{u}:\ \boldsymbol{E}_i\boldsymbol{u}\ge\boldsymbol{b}_i+\varepsilon_c\boldsymbol{1}\}$,
and we take the Euclidean projection of the previous control velocity onto this shrunken polygon,
$\boldsymbol{c}_i=\Pi_{\mathcal{F}_i^{\varepsilon}}(\boldsymbol{u}_{i,k-1})$. When $\mathcal{F}_i$ has
nonzero area but $\mathcal{F}_i^{\varepsilon}$ is empty, $\boldsymbol{c}_i$ is set to the average of the
vertices of $\mathcal{F}_i$, guaranteeing $\boldsymbol{c}_i\in\operatorname{int}\mathcal{F}_i$.

Let $s_m$ denote the signed distance from $\boldsymbol{c}_i$ to the $m$-th constraint edge:
\begin{equation}
s_m = \boldsymbol{n}_m \cdot \boldsymbol{c}_i - b_m > 0,
\label{eq:16}
\end{equation}
where $\boldsymbol{n}_m^{\mathsf T}$ is the $m$-th row of $\boldsymbol{E}_i$ and $b_m$ is the $m$-th
entry of $\boldsymbol{b}_i$.

Define the gauge function
\begin{equation}
\gamma_i(\boldsymbol{z}) = \max_m \frac{-\boldsymbol{n}_m \cdot \boldsymbol{z}}{s_m}.
\label{eq:17}
\end{equation}
The gauge map is then given by
\begin{equation}
g_i(\boldsymbol{z})=
\begin{cases}
\boldsymbol{c}_i+\dfrac{\|\boldsymbol{z}\|_\infty}{\gamma_i(\boldsymbol{z})}\,\boldsymbol{z}, & \boldsymbol{z}\neq\boldsymbol{0},\\[6pt]
\boldsymbol{c}_i, & \boldsymbol{z}=\boldsymbol{0},
\end{cases}
\label{eq:18}
\end{equation}
where $\|\boldsymbol{z}\|_\infty=\max(|z_1|,|z_2|)$ is the Minkowski functional of the square $(-1,1)^2$,
i.e., the ratio of the distance from the origin to $\boldsymbol{z}$ over the distance from the origin to
the square boundary along the same ray~\cite{tabas2022gauge,stolz2024masking}.

\begin{lemma}[Gauge Map~\cite{tabas2022gauge,stolz2024masking}]
\label{lem:gauge}
If $\mathcal{F}_i$ has nonzero area and $\boldsymbol{c}_i\in\operatorname{int}\mathcal{F}_i$, then $g_i$
is a homeomorphism, i.e., a continuous bijection with continuous inverse, from $\mathcal{B}$ onto
$\operatorname{int}\mathcal{F}_i$, and satisfies
\begin{equation}
\gamma_i\big(g_i(\boldsymbol{z})-\boldsymbol{c}_i\big)=\|\boldsymbol{z}\|_\infty,\qquad \boldsymbol{z}\in\mathcal{B}.
\label{eq:gauge-level}
\end{equation}
\end{lemma}

\begin{figure}[!t]
\centering
\includegraphics[width=200bp]{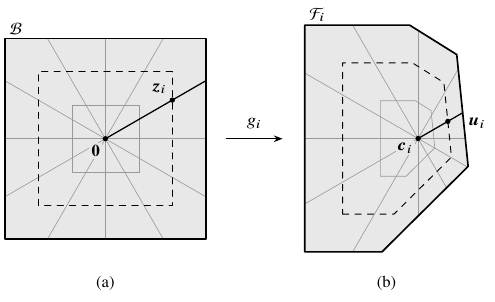}
\caption{Gauge map $g_i$.}
\label{fig:5}
\end{figure}

Equation~\eqref{eq:gauge-level} shows that $g_i$ maps every ray emanating from the origin in
$\mathcal{B}$ to the co-directional ray emanating from $\boldsymbol{c}_i$ in $\mathcal{F}_i$, preserving
the relative radial ratio to the boundary, as illustrated in Fig.~\ref{fig:5}.

When agent $i$ has no active neighbor or obstacle constraints, $\mathcal{F}_i=\mathcal{R}_i$; thus, in
open space, FSC-PPO shares the same action space as standard PPO, and smoothly contracts its action space
to $\mathcal{F}_i$ whenever constraints become active.

\subsection{Handling Degenerate and Empty Feasible Velocity Sets}
\label{sec:fallback}

In multi-agent environments, $\mathcal{F}_i$ depends on the states of neighboring agents and may have
zero area~\cite{vandenberg2011orca}. We handle the degenerate and empty cases separately.

\subsubsection{Degenerate Case}
When $\mathcal{F}_i$ is nonempty but has zero area, forming a line segment or a single point, we select
\begin{equation}
\boldsymbol{u}_i=\Pi_{\mathcal{F}_i}(\boldsymbol{u}_{i,k-1}),
\label{eq:19}
\end{equation}
i.e., the point in $\mathcal{F}_i$ closest to the previous control velocity.

\subsubsection{Empty Case}
When $\mathcal{F}_i=\emptyset$, we choose the least-violating velocity within the one-step reachable set
$\mathcal{R}_i$. The violation of a velocity $\boldsymbol{u}$ with respect to a half-plane constraint is
measured by its Euclidean distance $\operatorname{dist}(\boldsymbol{u},\mathcal{H})$, which equals zero
when $\boldsymbol{u}\in\mathcal{H}$. From~\eqref{eq:12} and~\eqref{eq:13},
\begin{equation}
\begin{gathered}
\operatorname{dist}(\boldsymbol{u},\mathcal{H}_{i|j})=\big(-\boldsymbol{n}_{ij}\cdot(\boldsymbol{u}-\bar{\boldsymbol{u}}_i-\tfrac12\boldsymbol{w}_{ij})\big)^+,\\
\operatorname{dist}(\boldsymbol{u},\mathcal{H}_{i|o})=\big(-\boldsymbol{n}_{io}\cdot(\boldsymbol{u}-\bar{\boldsymbol{u}}_i-\boldsymbol{w}_{io})\big)^+,
\end{gathered}
\label{eq:20}
\end{equation}
where $(x)^+=\max(x,0)$. Because neighboring agents can share avoidance responsibility whereas static
obstacles cannot, we prioritize obstacle constraints by solving
\begin{equation}
\begin{aligned}
\boldsymbol{u}_i=\arg\min_{\boldsymbol{u}\in\mathcal{R}_i}\Big(&\kappa\max_{\boldsymbol{o}\in\mathcal{L}_i}\operatorname{dist}(\boldsymbol{u},\mathcal{H}_{i|o})\\
&+\max_{j\in\mathcal{N}_i}\operatorname{dist}(\boldsymbol{u},\mathcal{H}_{i|j})\Big),
\end{aligned}
\label{eq:21}
\end{equation}
with $\kappa\gg 1$ ensuring strict priority for obstacle constraints.

\subsection{Network Architecture and Training}
\label{sec:network}

The policy network organizes each agent's local observation into a graph whose nodes represent the agent
itself, neighboring agents, its goal, and LiDAR return points, with edges encoding relative states. The
graph is processed by two graph attention (GAT) layers, followed by a fully connected (FC) layer and a
gated recurrent unit (GRU) that outputs the mean and standard deviation of a Gaussian distribution;
applying $\tanh$ to a sample yields $\boldsymbol{z}_i\in\mathcal{B}$. All agents share a single set of
policy parameters.

The value network applies an identical graph encoder to each agent, concatenates the agent's goal offset,
velocity, remaining episode time, and a radial sampling of its feasible velocity set—denoted collectively
by $\boldsymbol{y}_i$—averages across the team, and passes the result through a GRU and an FC layer to
estimate the team value.

\begin{figure}[!t]
\centering
\includegraphics[width=205bp]{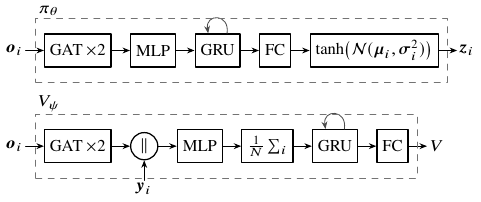}
\caption{Policy and value network architectures.}
\label{fig:6}
\end{figure}

Fig.~\ref{fig:6} illustrates the policy and value network architectures.

We adopt the centralized training with decentralized execution (CTDE) paradigm~\cite{yu2022mappo}. The
reward contains only the task reward $r_k$; during training, the value network $V_\psi$ computes
advantages $\hat A_k$ via generalized advantage estimation (GAE)~\cite{schulman2016gae}, while at
execution time each agent relies solely on its local observation. The rollout buffer stores latent
coordinates $\boldsymbol{z}_{i,k}$ and their log-probabilities under the $\tanh$-squashed Gaussian
distribution. Since $g_i$ does not depend on the policy parameters $\theta$ for a given state, letting
$\rho_{i,k}(\theta)=\pi_\theta(\boldsymbol{z}_{i,k}\mid\boldsymbol{o}_{i,\le k})/\pi_{\theta_{\mathrm{old}}}(\boldsymbol{z}_{i,k}\mid\boldsymbol{o}_{i,\le k})$
be the importance-sampling ratio, the standard PPO~\cite{schulman2017ppo} clipped objective is optimized
directly in $\boldsymbol{z}_{i,k}$-space~\cite{stolz2024masking}:
\begin{equation}
\begin{aligned}
L(\theta)={}&\mathbb{E}_{i,k}\Big[\min\big(\rho_{i,k}(\theta)\hat A_k,\ \operatorname{clip}(\rho_{i,k}(\theta),1-\varepsilon,1+\varepsilon)\hat A_k\big)\Big]\\
&+c_{\mathcal{H}}\,\mathbb{E}_{i,k}\big[\mathcal{H}(\pi_\theta(\cdot\mid\boldsymbol{o}_{i,\le k}))\big],
\end{aligned}
\label{eq:6}
\end{equation}
where $\varepsilon$ is the clipping parameter, $\mathcal{H}$ is the policy entropy, and $c_{\mathcal{H}}$
is the entropy coefficient.

\begin{algorithm}[!t]
\caption{FSC-PPO}
\label{alg:1}
\begin{algorithmic}[1]
\Require dynamics $f$ and its velocity map $\phi$; ORCA time horizon $\tau$; margins $\varepsilon_a$, $\varepsilon_o$, $\varepsilon_c$
\Ensure policy parameters $\theta$
\State Initialize the policy parameters $\theta$ and the value-network parameters $\psi$
\Repeat
\For{each time step $k$ and each agent $i\in\mathcal{N}$ in parallel}
\State Compute $\mathcal{R}_i$, $\bar{\boldsymbol{u}}_i$, and $\boldsymbol{q}_{i,k}$ from $\boldsymbol{x}_{i,k}$ \Comment{Section~\ref{sec:method-dynamics}}
\State Build $\mathcal{H}_{i|j}$ for $j\in\mathcal{N}_i$ and $\mathcal{H}_{i|o}$ for $\boldsymbol{o}\in\mathcal{L}_i$, and obtain $\mathcal{F}_i$ \Comment{\eqref{eq:12}--\eqref{eq:15}}
\State Sample $\boldsymbol{z}_i\sim\pi_\theta(\cdot\mid\boldsymbol{o}_i)$
\If{$\mathcal{F}_i$ has nonzero area}
\State Compute the center $\boldsymbol{c}_i$ from $\boldsymbol{u}_{i,k-1}$ and set $\boldsymbol{u}_{i,k}=g_i(\boldsymbol{z}_i)$ \Comment{\eqref{eq:16}--\eqref{eq:18}}
\ElsIf{$\mathcal{F}_i\neq\emptyset$}
\State $\boldsymbol{u}_{i,k}=\Pi_{\mathcal{F}_i}(\boldsymbol{u}_{i,k-1})$ \Comment{\eqref{eq:19}}
\Else
\State Set $\boldsymbol{u}_{i,k}$ to the least-violating velocity in $\mathcal{R}_i$ \Comment{\eqref{eq:21}}
\EndIf
\State Solve $\phi(\boldsymbol{x}_{i,k},\boldsymbol{a}_{i,k})=\boldsymbol{u}_{i,k}$ for $\boldsymbol{a}_{i,k}\in\mathcal{A}$ and apply it
\State Store $\big(\boldsymbol{o}_i,\ \boldsymbol{z}_i,\ \log\pi_\theta(\boldsymbol{z}_i\mid\boldsymbol{o}_i),\ r_k\big)$
\EndFor
\State Estimate the advantages $\hat A_k$ by generalized advantage estimation
\State Update $\theta$ by maximizing~\eqref{eq:6}, and update $\psi$ by regression on the returns
\Until{the training budget is reached}
\end{algorithmic}
\end{algorithm}

\section{Theoretical Analysis}
\label{sec:theory}

This section proves the equivalence of the optimization problem before and after introducing the gauge
map, establishes safety guarantees together with online monitoring criteria, and derives a suboptimality
upper bound for the restricted policy class relative to the globally optimal policy of optimization
problem~\eqref{eq:3}.

\subsection{Problem Equivalence}

\begin{definition}[Policy Classes]
Let $\Pi_u$ denote the class of decentralized policies
$\pi_u(\boldsymbol{u}_i \mid \boldsymbol{o}_{i,\le k})$ such that
$\pi_u(\operatorname{int}\mathcal{F}_i \mid \boldsymbol{o}_{i,\le k}) = 1$ whenever the feasible velocity
set has nonzero area, i.e., $\operatorname{int}\mathcal{F}_i \neq \emptyset$, while in boundary states where
$\mathcal{F}_i$ is degenerate or empty, the executed velocity is deterministically assigned by the
fallback rule~\eqref{eq:19} or~\eqref{eq:21}. Let $\Pi_z$ denote the class of decentralized policies
$\pi_z(\boldsymbol{z}_i \mid \boldsymbol{o}_{i,\le k})$ supported on $\mathcal{B} = (-1,1)^2$.
\end{definition}

Directly selecting control velocities in $\Pi_u$ and selecting latent coordinates in $\Pi_z$ via FSC-PPO
correspond to the following two optimization problems:
\begin{equation}
\begin{aligned}
(P_u) \quad &\max_{\pi_u \in \Pi_u} J(\pi_u), \quad \text{s.t. } \boldsymbol{x}_{i,k+1} = f\big(\boldsymbol{x}_{i,k}, \phi^{-1}(\boldsymbol{u}_{i,k})\big), \\
(P_z) \quad &\max_{\pi_z \in \Pi_z} J(\pi_z), \quad \text{s.t. } \boldsymbol{x}_{i,k+1} = f\big(\boldsymbol{x}_{i,k}, \phi^{-1}(g_i(\boldsymbol{z}_{i,k}))\big).
\end{aligned}
\label{eq:two-problems}
\end{equation}

\begin{theorem}[Problem Equivalence]
\label{thm:equivalence}
For any $\pi_z \in \Pi_z$, let $\pi_u = (g_i)_{\#}\pi_z$ be the pushforward distribution of
$\boldsymbol{u}_i = g_i(\boldsymbol{z}_i)$, extended as the Dirac measure at the corresponding fallback
velocity in degenerate or empty-set states. Then:
\begin{enumerate}
\item The mapping $\pi_z \mapsto \pi_u$ is a surjection from $\Pi_z$ onto $\Pi_u$, and forms a bijection
on all states where the feasible velocity set has nonzero area;
\item $\pi_z$ and $\pi_u$ induce identical closed-loop trajectory distributions, so that
$J(\pi_z) = J(\pi_u)$;
\item In states where $\mathcal{F}_i$ has nonzero area, for any parameterized policy $\pi_\theta$
admitting a density and its induced policy $\pi_{u,\theta} = (g_i)_{\#}\pi_\theta$, the PPO
importance-sampling ratio satisfies
    \begin{equation*}
    \rho_k(\theta) = \frac{\pi_\theta(\boldsymbol{z}_{i,k} \mid \boldsymbol{o}_{i,\le k})}{\pi_{\theta_{\mathrm{old}}}(\boldsymbol{z}_{i,k} \mid \boldsymbol{o}_{i,\le k})} = \frac{\pi_{u,\theta}(\boldsymbol{u}_{i,k} \mid \boldsymbol{o}_{i,\le k})}{\pi_{u,\theta_{\mathrm{old}}}(\boldsymbol{u}_{i,k} \mid \boldsymbol{o}_{i,\le k})} \quad \text{a.e.}
    \end{equation*}
\end{enumerate}
Consequently, $(P_z)$ and $(P_u)$ are globally equivalent in their optimal solutions, and on all states
with nonempty feasible-set interior, single-step PPO policy-gradient updates in latent space and
control-velocity space are identical~\cite{stolz2024masking}.
\end{theorem}

FSC-PPO computes policy entropy in $\boldsymbol{z}_i$-space. By~\eqref{eq:18}, the differential entropies
of $\boldsymbol{u}_i$ and $\boldsymbol{z}_i$ satisfy~\cite{cover2006information}
\begin{equation}
\mathcal{H}(\boldsymbol{u}_i)=\mathcal{H}(\boldsymbol{z}_i)+2\,\mathbb{E}\Big[\log\frac{\|\boldsymbol{z}_i\|_\infty}{\gamma_i(\boldsymbol{z}_i)}\Big].
\label{eq:entropy}
\end{equation}
The second term on the right-hand side of~\eqref{eq:entropy} depends solely on the direction of
$\boldsymbol{z}_i$. Directly maximizing $\mathcal{H}(\boldsymbol{u}_i)$ biases exploration toward wider
directions of $\mathcal{F}_i$, whereas maximizing $\mathcal{H}(\boldsymbol{z}_i)$ in FSC-PPO promotes
uniform directional exploration.

\subsection{Safety Guarantees and Online Monitoring Criteria}
\label{sec:safety}

This subsection first establishes continuous-time safety conditions for the agents, and then derives
online safety monitoring criteria verifiable by each agent with zero extra computational overhead.

\begin{lemma}[Action Feasibility]
\label{lem:actions}
For any $\pi_u\in\Pi_u$ and any time step, $\boldsymbol{u}_i\in\mathcal{R}_i$ and the inverted control
input satisfies $\boldsymbol{a}_i=\phi^{-1}(\boldsymbol{u}_i)\in\mathcal{A}$.
\end{lemma}

\begin{proposition}[Inter-Agent Collision Avoidance]
\label{prop:agents}
Under~\eqref{eq:sensing-cond}, if $\|\boldsymbol{q}_{i,k}-\boldsymbol{q}_{j,k}\|\ge R_a$ for all
$i\neq j$ at decision step $t_k$, then for any $\pi_u\in\Pi_u$ and any $i\neq j$, the continuous-time
trajectories satisfy
\begin{equation}
\|\boldsymbol{p}_i(t)-\boldsymbol{p}_j(t)\|
\ge R_a -\Delta t(e_{i\mid j,k}+e_{j\mid i,k}), \quad t\in[t_{k+\ell},t_{k+\ell+1}],
\label{eq:interagent}
\end{equation}
where
\begin{equation}
e_{i\mid j,k}=\operatorname{dist}(\boldsymbol{u}_{i,k},\mathcal{H}_{i|j,k}),\quad e_{j\mid i,k}=\operatorname{dist}(\boldsymbol{u}_{j,k},\mathcal{H}_{j|i,k})
\label{eq:agent-violation}
\end{equation}
are the reciprocal half-plane velocity violations~\cite{vandenberg2011orca} (set to $0$ when the pair
lies outside sensing radius $R$). In particular:
\begin{enumerate}
\item When $\mathcal{F}_{i,k}\neq\emptyset$ and $\mathcal{F}_{j,k}\neq\emptyset$, Lemma~\ref{lem:gauge}
and~\eqref{eq:19} imply $e_{i\mid j,k}=e_{j\mid i,k}=0$, so
$\|\boldsymbol{p}_i(t)-\boldsymbol{p}_j(t)\|\ge R_a>2r$ holds throughout $[t_{k+\ell},t_{k+\ell+1}]$;
\item When $\mathcal{F}_{i,k}=\emptyset$ or $\mathcal{F}_{j,k}=\emptyset$ (invoking
fallback~\eqref{eq:21}), if the combined violation displacement does not exceed the safety margin,
\begin{equation}
\Delta t\big(e_{i\mid j,k}+e_{j\mid i,k}\big)\le\varepsilon_a,
\label{eq:agent-safe-violation}
\end{equation}
then $R_a=2r+\varepsilon_a$ guarantees $\|\boldsymbol{p}_i(t)-\boldsymbol{p}_j(t)\|\ge 2r$ for all
$t\in[t_{k+\ell},t_{k+\ell+1}]$.
\end{enumerate}
\end{proposition}

\begin{proposition}[Obstacle Collision Avoidance]
\label{prop:obstacles}
Under~\eqref{eq:sensing-cond} and the LiDAR boundary-coverage conditions~\eqref{eq:lidar-cond}, if
$\operatorname{dist}(\boldsymbol{q}_{i,k},\mathcal{O})\ge r$ at decision step $t_k$, then for every
return point $\boldsymbol{o}\in\mathcal{L}_{i,k}$,
\begin{equation}
\|\boldsymbol{p}_i(t)-\boldsymbol{o}\|
\ge \rho_o-\Delta t\,e_{i\mid o,k}
\ge \rho_o-\xi_{i,k},
\quad
t\in[t_{k+\ell},t_{k+\ell+1}],
\label{eq:return-point-bound}
\end{equation}
where
\begin{equation}
e_{i\mid o,k}=\operatorname{dist}(\boldsymbol{u}_{i,k},\mathcal{H}_{i\mid o,k})
\label{eq:obstacle-violation}
\end{equation}
is the obstacle half-plane velocity violation,
$E^o_{i,k}=\max_{\boldsymbol{o}\in\mathcal{L}_{i,k}}e_{i\mid o,k}$ ($0$ if
$\mathcal{L}_{i,k}=\emptyset$), and $\xi_{i,k}=\Delta t\,E^o_{i,k}$ is the maximum one-step obstacle
violation displacement. In particular:
\begin{enumerate}
\item When $\mathcal{F}_{i,k} \neq \emptyset$, we have $\xi_{i,k}=0$ and
\begin{equation}
\operatorname{dist}(\boldsymbol{p}_i(t),\mathcal{O})\ge r,
\quad
t\in[t_{k+\ell},t_{k+\ell+1}];
\label{eq:obstacle-safety}
\end{equation}
\item When $\mathcal{F}_{i,k} = \emptyset$, if $0\le\xi_{i,k}\le\varepsilon_o$ and every
$\boldsymbol{y}\in\Gamma_i$ satisfies at least one of the tightened coverage conditions
\begin{equation}
\begin{aligned}
\text{(a)}\quad&
\exists\,\boldsymbol{o}\in\mathcal{L}_{i,k}:
\|\boldsymbol{y}-\boldsymbol{o}\|
\le\varepsilon_o-\xi_{i,k};\\
\text{(b)}\quad&
\boldsymbol{y}\in[\boldsymbol{o},\boldsymbol{o}']
\subseteq\partial\mathcal{O},\quad
\boldsymbol{o},\boldsymbol{o}'\in\mathcal{L}_{i,k},\\
&
\|\boldsymbol{o}-\boldsymbol{o}'\|
\le 2\sqrt{(\rho_o-\xi_{i,k})^2-r^2},
\end{aligned}
\label{eq:robust-obstacle-coverage}
\end{equation}
then~\eqref{eq:obstacle-safety} continues to hold.
\end{enumerate}
\end{proposition}

By Propositions~\ref{prop:agents} and~\ref{prop:obstacles}, while constructing $\mathcal{F}_{i,k}$ and
solving~\eqref{eq:21}, each agent outputs a zero-overhead online safety indicator:
\begin{equation}
\boldsymbol{m}_{i,k} = \Big(\mathds{1}[\mathcal{F}_{i,k}\neq\emptyset],\ \Delta t\max_{j\in\mathcal{N}_i} e_{i\mid j,k},\ \xi_{i,k}\Big),
\label{eq:monitor-tuple}
\end{equation}
which directly classifies the current decision into three regimes:
\begin{itemize}
\item \textbf{Safe:} the feasible set is nonempty, $\mathds{1}[\mathcal{F}_{i,k}\neq\emptyset]=1$, so both
violation displacements are $0$. Whenever interacting neighbors also satisfy this condition,
Propositions~\ref{prop:agents} and~\ref{prop:obstacles} guarantee a collision-free step and preserve the
separation preconditions for the next step; for obstacle-free single integrators, this holds at all steps
by Theorem~\ref{thm:single-integrator} in Appendix~\ref{app:proofs}.
\item \textbf{Margin-buffered safe:} the feasible set is empty, $\mathds{1}[\mathcal{F}_{i,k}\neq\emptyset]=0$,
yet $\Delta t\max_{j\in\mathcal{N}_i} e_{i\mid j,k}\le\varepsilon_a/2$ and $\xi_{i,k}\le\varepsilon_o$.
By Propositions~\ref{prop:agents} and~\ref{prop:obstacles}, the one-step motion remains protected by the
safety margins $(\varepsilon_a,\varepsilon_o)$.
\item \textbf{Potential collision risk:} the feasible set is empty,
$\mathds{1}[\mathcal{F}_{i,k}\neq\emptyset]=0$, with
$\Delta t\max_{j\in\mathcal{N}_i} e_{i\mid j,k}>\varepsilon_a/2$ or $\xi_{i,k}>\varepsilon_o$. The
sufficient one-step safety condition fails, signaling potential collision risk.
\end{itemize}

\subsection{Suboptimality Upper Bound}
\label{sec:suboptimality}

Because ORCA half-planes are sufficient rather than necessary for collision avoidance, $\Pi_u$ is a
proper subset of the feasible policy set of optimization problem~\eqref{eq:3}.

\begin{proposition}[Conservatism of $\Pi_u$]
\label{prop:conservatism}
Consider two single-integrator agents in an obstacle-free environment satisfying~\eqref{eq:sensing-cond},
initialized at $\boldsymbol{q}_i=\boldsymbol{0}$ and $\boldsymbol{q}_j=(d,0)$ with
$R_a<d<\min\{R,\ R_a+2\tau\bar a\}$. Choosing $\boldsymbol{u}_i=\boldsymbol{u}_j=(\bar a,0)$ maintains
constant separation $d>2r$ and satisfies all constraints of optimization problem~\eqref{eq:3}, yet
$(\bar a,0)\notin\mathcal{F}_i$ and is therefore excluded from $\Pi_u$.
\end{proposition}

We next quantify the suboptimality gap induced by this restriction. For any feasible policy $\pi$ of
optimization problem~\eqref{eq:3}, define its minimum clearance relative to the ORCA safety radii and the
first goal-reaching step of agent $i$ as
\begin{equation}
\begin{gathered}
\eta_a(\pi)=\inf_{t\ge 0,\,i\neq j}\|\boldsymbol{p}_i(t)-\boldsymbol{p}_j(t)\|-R_a,\\
\eta_o(\pi)=\inf_{t\ge 0,\,i}\operatorname{dist}\big(\boldsymbol{p}_i(t),\mathcal{O}\big)-\rho_o,\\
K_i(\pi)=\min\{k:\ \|\boldsymbol{p}_{i,k}-\boldsymbol{g}_i\|\le\epsilon\}.
\end{gathered}
\label{eq:clearance}
\end{equation}

\begin{theorem}[Suboptimality Upper Bound]
\label{thm:slowdown}
Let $\pi$ be a feasible policy of optimization problem~\eqref{eq:3} starting from the initial
condition~\eqref{eq:init-cond} with strictly positive clearances $\eta_a(\pi)>0$ and $\eta_o(\pi)>0$.
Define
\begin{equation}
\begin{gathered}
\kappa=\begin{cases}\sqrt2\,\tau\bar a, & \text{single integrator},\\ \sqrt2\,\tau\,(v_{\max}+\delta), & \text{double integrator},\end{cases}\\
m=\max\Big\{2,\ \Big\lfloor\kappa\max\Big(\frac{2}{\eta_a(\pi)},\frac{1}{\eta_o(\pi)}\Big)\Big\rfloor+1\Big\},
\end{gathered}
\label{eq:slowdown}
\end{equation}
where $v_{\max}$ and $\delta$ are the per-component velocity bound and maximum one-step velocity
increment of the double integrator as defined in Appendix~\ref{app:dynamics}. Then there exists a policy
$\tilde\pi\in\Pi_u$ under which all agents follow the exact same geometric paths as under $\pi$, and:
\begin{enumerate}
\item $K_i(\tilde\pi)\le m\,K_i(\pi)$;
\item If agents remain at their goals after arrival under $\pi$, then ignoring the finite episode
horizon, the discounted goal reward
$G_i=\lambda_{\mathrm{goal}}\sum_{k\ge 0}\gamma^k\mathds{1}\big[\|\boldsymbol{p}_{i,k}-\boldsymbol{g}_i\|\le\epsilon\big]$
satisfies $G_i(\tilde\pi)\ge\gamma^{(m-1)K_i(\pi)}\,G_i(\pi)$.
\end{enumerate}
\end{theorem}

The gap between $\Pi_u$ and the globally feasible policy set of~\eqref{eq:3} stems from two sources:
first, the spatial margins $\varepsilon_a,\varepsilon_o$ exclude trajectories whose clearance falls below
$(R_a,\rho_o)$, such as passages narrower than $2\rho_o$; second, the lookahead horizon $\tau$ introduces
a slowdown factor that inflates arrival time by at most
$m=\mathcal{O}\big(\tau/\min(\eta_a,\eta_o)\big)$.

\section{Experiments}
\label{sec:experiments}

This section evaluates FSC-PPO from five perspectives: main benchmark comparison, feasible-set ablation,
zero-shot scale generalization, runtime safety monitoring, and physics-based validation in Webots.

\subsection{Experimental Setup}
\label{sec:experiment-setup}

\begin{table*}[!t]
\centering
\caption{Comparison Results on Both Environments ($N=8$, $8$ Obstacles, $256$ Scenarios, $1024$ Steps per Episode). Rates are in \%. Primary settings of FSC-PPO and RL baselines report mean $\pm$ std over $3$ seeds; remaining entries are single models. First-reach step is the median step at which goal-reaching agents first enter the goal region.}
\label{tab:2}
\footnotesize\setlength{\tabcolsep}{4pt}
\begin{tabular}{@{}llcccccc@{}}
\toprule
Environment & Method & Safe Rate & Reach Rate & Success Rate & Team Success & First-Reach Step & Return \\
\midrule
Single Integrator & FSC-PPO & $100.0\pm0.0$ & $94.9\pm2.5$ & $94.9\pm2.5$ & $69.7\pm13.6$ & $79.0\pm0.8$ & $85.8\pm2.4$ \\
 & InforMARL ($5.0$) & $99.1\pm0.5$ & $63.3\pm0.2$ & $62.7\pm0.4$ & $3.3\pm0.2$ & $82.3\pm2.1$ & $48.7\pm1.0$ \\
 & InforMARL ($1.0$) & $86.0$ & $73.9$ & $63.3$ & $3.9$ & $77$ & $62.3$ \\
 & InforMARL ($0.2$) & $56.9$ & $100.0$ & $56.9$ & $2.7$ & $66$ & $94.9$ \\
 & InforMARL-Lagrangian ($0.5$) & $99.8\pm0.2$ & $59.5\pm0.7$ & $59.4\pm0.6$ & $2.6\pm0.7$ & $93.7\pm4.0$ & $42.6\pm0.6$ \\
 & InforMARL-Lagrangian ($0.1$) & $50.8$ & $100.0$ & $50.8$ & $2.0$ & $65$ & $95.3$ \\
 & InforMARL-Lagrangian ($2.0$) & $100.0$ & $59.3$ & $59.3$ & $2.7$ & $93$ & $41.1$ \\
 & GCBF+ & $99.5$ & $95.5$ & $95.0$ & $68.0$ & $127$ & $82.4$ \\
 & ORCA & $100.0$ & $91.4$ & $91.4$ & $52.7$ & $125$ & $78.4$ \\
\midrule
Double Integrator & FSC-PPO & $99.7\pm0.1$ & $98.9\pm0.2$ & $98.6\pm0.3$ & $90.6\pm2.0$ & $129.3\pm0.5$ & $86.4\pm0.8$ \\
 & InforMARL ($5.0$) & $99.4\pm0.0$ & $73.3\pm1.1$ & $72.8\pm1.2$ & $9.5\pm0.8$ & $142.7\pm2.4$ & $54.7\pm1.8$ \\
 & InforMARL ($1.0$) & $96.1$ & $77.8$ & $74.9$ & $12.1$ & $139$ & $60.6$ \\
 & InforMARL ($0.2$) & $65.2$ & $100.0$ & $65.2$ & $9.8$ & $121$ & $89.6$ \\
 & InforMARL-Lagrangian ($0.5$) & $95.2\pm5.0$ & $73.7\pm4.3$ & $70.4\pm0.7$ & $6.2\pm2.2$ & $145.0\pm7.0$ & $54.7\pm6.7$ \\
 & InforMARL-Lagrangian ($0.1$) & $50.5$ & $100.0$ & $50.5$ & $2.0$ & $120$ & $90.0$ \\
 & InforMARL-Lagrangian ($2.0$) & $99.3$ & $53.4$ & $53.2$ & $0.8$ & $143$ & $28.5$ \\
 & GCBF+ & $99.7$ & $97.4$ & $97.2$ & $82.0$ & $167$ & $81.2$ \\
 & ORCA & $99.7$ & $95.7$ & $95.5$ & $67.6$ & $150$ & $81.9$ \\
\bottomrule
\end{tabular}
\end{table*}

\subsubsection{Environments}
Experiments are conducted on the single-integrator and double-integrator
environments~\cite{zhang2025gcbfplus}. The explicit dynamics and inverse control formulas are given in
Appendix~\ref{app:dynamics}, and environment parameters are listed in Table~\ref{tab:1} in
Appendix~\ref{app:hyperparameters}. The workspace is unbounded. During training, initial agent positions,
goal positions, and randomly oriented rectangular obstacles are sampled inside a square region, with all
agents starting at rest; LiDAR returns within distance $R-0.1\text{ m}$ of the agent are used to
construct obstacle constraints.

\subsubsection{Task Reward}
The team task reward is computed by~\eqref{eq:28} in Section~\ref{sec:problem}, where the nominal control
input $\boldsymbol{a}^{\mathrm{nom}}_{i,k}$ is given by a linear quadratic regulator (LQR) and the
weights are set to $\lambda_{\mathrm{nom}}=\lambda_{\mathrm{goal}}=0.1$~\cite{zhang2025gcbfplus}.

\subsubsection{Hyperparameters}
Hyperparameters for FSC-PPO and all baselines are listed in Tables~\ref{tab:5}--\ref{tab:8} in
Appendix~\ref{app:hyperparameters}. FSC-PPO uses the same hyperparameter set across both environments.

\subsubsection{Implementation}
FSC-PPO is implemented in JAX; feasible-velocity-set construction and the gauge map are compiled jointly
with the network forward pass and executed in parallel on a GPU. Experiments are run on an NVIDIA GeForce
RTX 4090 D GPU and an Intel Core i7-13700 CPU. Each training update takes approximately $2.5$--$2.6\text{
s}$ on the double integrator and $2.1$--$2.4\text{ s}$ on the single integrator, corresponding to
$5.5$--$5.9\text{ h}$ and $4.7$--$5.3\text{ h}$ for $8000$ updates, respectively. During closed-loop
inference for $N=8$ agents, FSC-PPO achieves a median latency of $2.47$--$2.49\text{ ms}$ per step on CPU
and $2.50$--$2.55\text{ ms}$ on GPU, with P95 $\le 3.41\text{ ms}$, well within real-time control budgets.

\subsection{Baselines}
\label{sec:baselines}

We compare FSC-PPO against four baseline methods:

\subsubsection{InforMARL~\cite{nayak2023informarl}}
A graph-neural-network multi-agent PPO method that adds a $[-1,0]$ collision penalty to~\eqref{eq:28} to
learn avoidance, evaluated across multiple penalty weights listed in Table~\ref{tab:2} and
Appendix~\ref{app:hyperparameters} to inspect the safety--completion trade-off.

\subsubsection{InforMARL-Lagrangian~\cite{nayak2023informarl,gu2023macpo}}
MAPPO-Lagrangian with the InforMARL graph architecture, formulating inter-agent and agent--obstacle
avoidance as two cost constraints, likewise evaluated across multiple initial Lagrangian multipliers.

\subsubsection{GCBF+~\cite{zhang2025gcbfplus}}
A method that jointly learns a graph control barrier function and control policy. We evaluate its
publicly released pre-trained models trained on the identical benchmark setup.

\subsubsection{ORCA~\cite{vandenberg2011orca}}
A non-learning geometric baseline. For a controlled comparison, it uses the exact same feasible velocity
set, safety margins, and empty-set fallback rule as FSC-PPO, selecting the velocity in the feasible set
closest to the nominal controller's velocity.

All methods are evaluated on identical scenarios, task rewards, and metrics. FSC-PPO, InforMARL, and
InforMARL-Lagrangian are each trained for $8000$ updates; FSC-PPO and the primary settings of both RL
baselines are trained across $3$ random seeds, while the auxiliary trade-off settings use $1$ seed each.

\begin{figure*}[!t]
\centering
\includegraphics[width=425bp]{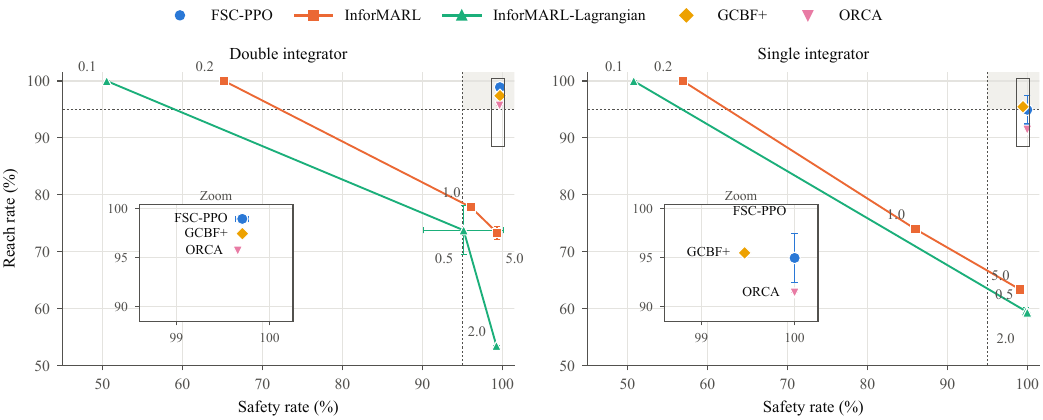}
\caption{Safety--reach trade-off. Point labels indicate the penalty weight or initial multiplier. Error bars show one standard deviation.}
\label{fig:7}
\end{figure*}

\subsection{Evaluation Protocol and Metrics}
\label{sec:evaluation}

\subsubsection{Evaluation Protocol}
Deterministic policies are evaluated on $256$ random test scenarios of $1024$ steps each. For multi-seed
methods, we report the mean and standard deviation across seeds.

\subsubsection{Metrics}
Collisions and goal arrival follow the continuous-time definitions in Section~\ref{sec:problem}. We
report:
\begin{itemize}
\item \textit{Safe Rate:} Fraction of agents incurring zero collisions over the episode.
\item \textit{Reach Rate:} Fraction of agents within the $\epsilon$-neighborhood of their goals at
episode end.
\item \textit{Success Rate:} Fraction of agents that are both safe and at their goals at episode end.
\item \textit{Team Success Rate:} Fraction of scenarios in which all agents succeed simultaneously.
\item \textit{First-Reach Step:} Median step at which goal-reaching agents first arrive within $\epsilon$
of their goals.
\item \textit{Return:} Undiscounted cumulative sum of~\eqref{eq:28} over the episode.
\end{itemize}

In addition, for FSC-PPO and ORCA, we record at every decision step the feasible-set status---nonempty
interior, degenerate, or empty---and half-plane constraint violations to evaluate runtime safety
monitoring.

\subsection{Main Results}
\label{sec:main-results}

\begin{figure}[!t]
\centering
\includegraphics[width=\columnwidth]{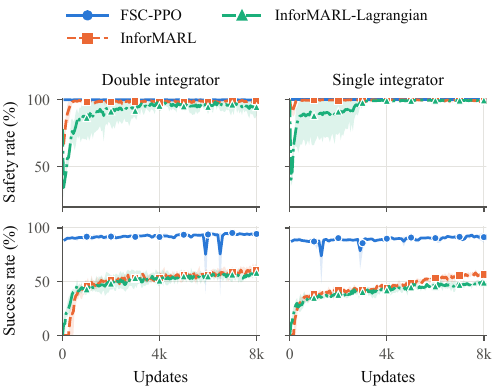}
\caption{Evaluation curves during training.}
\label{fig:8}
\end{figure}

\textbf{(1) FSC-PPO achieves superior task completion and sample efficiency while maintaining high safety.}
Table~\ref{tab:2} and Fig.~\ref{fig:7} present the quantitative comparison and safety--completion
trade-off. In safety, FSC-PPO matches GCBF+ and ORCA on both dynamics and meets or exceeds every
configuration of the RL baselines: all single-integrator seeds incur zero collisions, while the rare
double-integrator collisions occur exclusively on empty-set fallback decisions. In task completion, no
hyperparameter setting of the RL baselines achieves high safety and high reach rate simultaneously,
whereas FSC-PPO substantially raises both reach rate and team success rate without sacrificing safety,
and surpasses GCBF+ on the double integrator.

Fig.~\ref{fig:8} compares the training curves of the learning-based methods. FSC-PPO exceeds the
$8000$-update success rate of the RL baselines within roughly $1000$ updates, demonstrating markedly
higher sample efficiency. Moreover, FSC-PPO maintains high safety throughout training, whereas penalty-
and Lagrangian-based baselines must experience extensive collisions to gradually acquire avoidance
behavior.

On the single integrator, across-seed variance in team success stems mainly from boundary effects of the
indicator goal reward in~\eqref{eq:28}, while individual reach and safety rates remain consistently high
across all seeds.

\subsection{Ablation Study}
\label{sec:ablation}

\textbf{(2) On the identical feasible velocity set, reinforcement learning preserves safety while substantially improving task completion and reducing stalling near obstacles.}
As shown in Table~\ref{tab:2}, FSC-PPO achieves the same safe rate as ORCA—which uses the exact same
feasible velocity set and fallback rule—yet markedly improves reach rate, team success rate, and
first-reach steps. Counting stalled agents near obstacles at episode end, FSC-PPO sharply reduces stalling
on both dynamics and achieves full team arrival across many scenarios where ORCA stalls.

\begin{figure*}[!t]
\centering
\includegraphics[width=420bp]{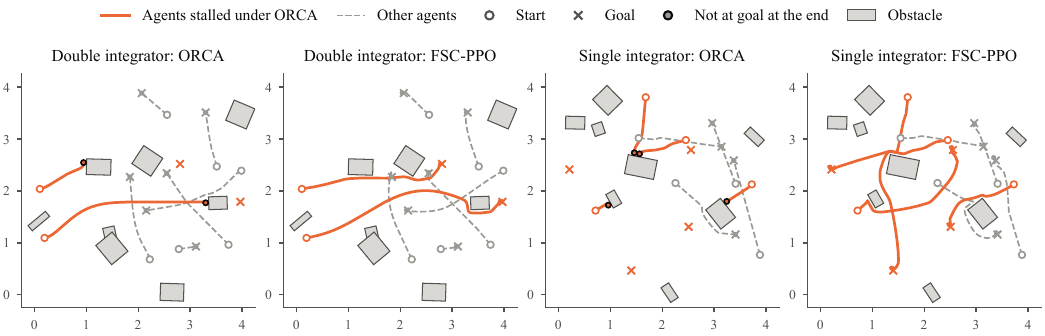}
\caption{ORCA and FSC-PPO trajectories in matched scenarios. Filled circles mark final positions.}
\label{fig:9}
\end{figure*}

Fig.~\ref{fig:9} contrasts trajectories of both methods in representative scenarios. Because ORCA
greedily projects a goal-directed nominal velocity onto the feasible set, agents easily stall behind
obstacles; FSC-PPO instead selects velocities freely within the feasible set to initiate early detours.

\subsection{Scale Generalization}
\label{sec:scale}

For scale generalization, we evaluate obstacle-free $8\text{ m}\times 8\text{ m}$ environments with
$N \in \{8, 16, 32, 64, 128, 256\}$ agents across $32$ scenarios per scale and $4096$ steps per episode.
All learned policies are transferred zero-shot from $N=8$ training. Both FSC-PPO and ORCA construct
constraints using only the $M=32$ nearest neighbors.

\begin{figure*}[!t]
\centering
\includegraphics[width=290bp]{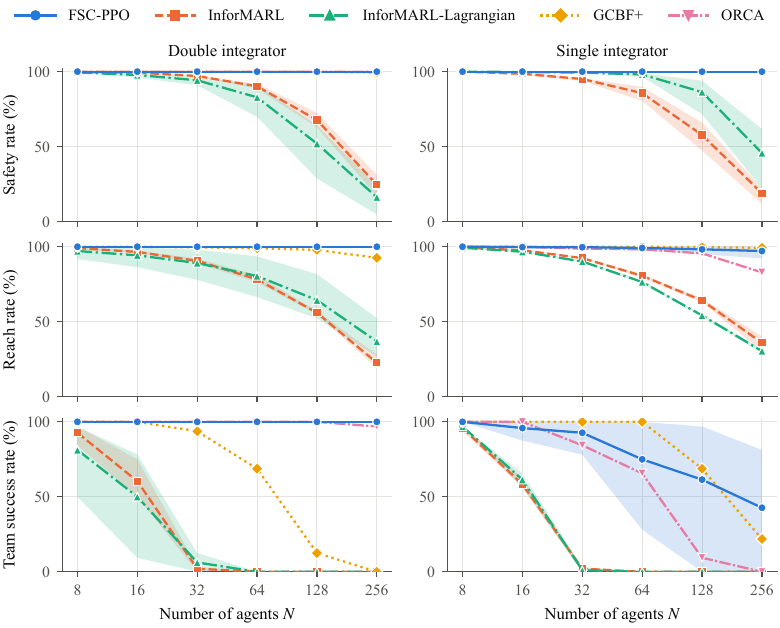}
\caption{Zero-shot scale generalization.}
\label{fig:10}
\end{figure*}

\textbf{(3) Policies trained by FSC-PPO on small teams generalize zero-shot to much larger swarms.} As
illustrated in Fig.~\ref{fig:10}, on the double integrator FSC-PPO maintains complete safety and full
team arrival across all scales up to $N=256$, matching or outperforming every baseline while the RL
baselines degrade rapidly as $N$ grows. On the single integrator, FSC-PPO, GCBF+, and ORCA all preserve
complete safety; FSC-PPO significantly outperforms the RL baselines and ORCA in reach rate and team
success rate at medium and large scales, performing on par with GCBF+ overall. Complete numerical results
are reported in Appendix~\ref{app:scale}.

\subsection{Runtime Safety Monitoring}
\label{sec:safety-statistics}

\begin{table*}[!t]
\centering
\caption{Runtime Safety Monitoring Statistics (Main Panel: $N=8$, $8$ Obstacles, $256$ Scenarios, $1024$ Steps per Episode; Plus $N=256$ Scale-Generalization Empty-Set Rate). FSC-PPO reports mean $\pm$ std over $3$ seeds in the upper rows and totals over $3$ seeds in the collision-count rows; ORCA is a single model.}
\label{tab:3}
\footnotesize\setlength{\tabcolsep}{6pt}
\begin{tabular}{@{}lcccc@{}}
\toprule
Online Monitoring Metric & \multicolumn{2}{c}{Double Integrator} & \multicolumn{2}{c}{Single Integrator} \\
\cmidrule(lr){2-3}\cmidrule(lr){4-5}
 & FSC-PPO & ORCA & FSC-PPO & ORCA \\
\midrule
Feasible-set non-empty rate ($\mathcal{F}_{i,k}\neq\emptyset$) & $99.9925\%\pm0.0003\%$ & $99.9736\%$ & $100.0\%$ & $100.0\%$ \\
Degenerate projection rate~\eqref{eq:19} & $(3.8\pm0.7)\times10^{-6}$ & $9.1\times10^{-5}$ & $0$ & $6.5\times10^{-4}$ \\
Empty-set rate ($\mathcal{F}_{i,k}=\emptyset$,~\eqref{eq:21}) & $(7.5\pm0.3)\times10^{-5}$ & $2.6\times10^{-4}$ & $0$ & $0$ \\
Large-scale empty-set rate ($N=256$) & $(5.4\pm0.2)\times10^{-4}$ & $6.2\times10^{-4}$ & $0$ & $5.3\times10^{-4}$ \\
Max half-plane numerical residual when $\mathcal{F}_{i,k}\neq\emptyset$ ($\mathrm{m/s}$) & $1.9\times10^{-7}$ & $9.5\times10^{-7}$ & $0$ & $9.2\times10^{-7}$ \\
\midrule
Pairwise collisions when Prop.~\ref{prop:agents} holds & $0 / 1{,}094{,}627$ & --- & $0 / 1{,}225{,}872$ & --- \\
Collisions under $\mathcal{F}_{i,k}\neq\emptyset$ & $0$ & --- & $0$ & --- \\
Collisions under $\mathcal{F}_{i,k}=\emptyset$ & $12$ & --- & $0$ & --- \\
Empty-set detection rate of collisions & $100.0\%$ & --- & --- & --- \\
\bottomrule
\end{tabular}
\end{table*}

\begin{figure}[!t]
\centering
\includegraphics[width=240bp]{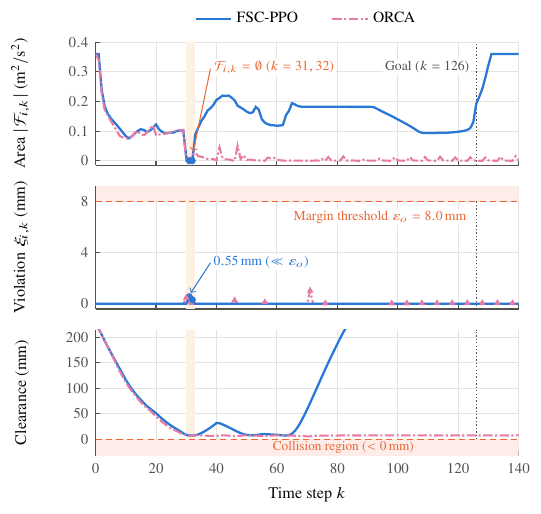}
\caption{Runtime safety monitoring for FSC-PPO and ORCA (scenario $105$, agent $5$).}
\label{fig:monitor}
\end{figure}

This subsection evaluates the online safety criteria of Section~\ref{sec:safety} during execution: at
every decision step, each agent records whether $\mathcal{F}_{i,k}\neq\emptyset$ and, whenever empty-set
fallback $\mathcal{F}_{i,k}=\emptyset$ is triggered, directly inspects its violation displacements
$\Delta t\,e_{i\mid j,k}$ and $\xi_{i,k}=\Delta t\,E^o_{i,k}$ against the safety margins
$(\varepsilon_a,\varepsilon_o)$.

\textbf{(4) Online safety monitoring achieves $100\%$ detection of all collision events, and the learned policy markedly reduces feasible-set degeneracy and emptiness.}
As shown in Table~\ref{tab:3}, on the single integrator FSC-PPO keeps its feasible velocity set nonempty
across both the obstacle benchmark and the $N=256$ large-scale test with zero degenerate projections or
empty-set fallbacks, corroborating Theorem~\ref{thm:single-integrator} in Appendix~\ref{app:proofs}. On
the double integrator, the vast majority of decisions remain nonempty, with degenerate-projection and
empty-set-fallback rates roughly an order of magnitude lower than ORCA, indicating that the learned
policy proactively avoids feasible-set contraction.

For monitoring reliability, FSC-PPO incurs zero collisions whenever $\mathcal{F}_{i,k}\neq\emptyset$.
Every collision event on the double integrator is $100\%$ detected online at its onset via
$\mathcal{F}_{i,k}=\emptyset$, while the vast majority of transient empty-set fallbacks are safely
absorbed by the least-violating rule~\eqref{eq:21} and the safety margins.

Fig.~\ref{fig:monitor} contrasts the real-time monitoring traces in a double-integrator test scenario. As
the agent approaches an obstacle at high speed, FSC-PPO triggers only brief empty-set fallbacks whose
online violation displacement stays well below the safety margin $\varepsilon_o$, confirming that the
one-step motion remains margin-buffered with positive physical clearance; the policy then executes a
tangential detour, restores the feasible-set area, and reaches its goal. By contrast, ORCA is
continuously pulled toward the obstacle by the nominal controller, causing persistent feasible-set
collapse, repeated empty-set fallbacks, and eventual stalling.

\subsection{Physics-Based Validation in Webots}
\label{sec:webots}

\begin{figure}[!t]
\centering
\includegraphics[width=\columnwidth]{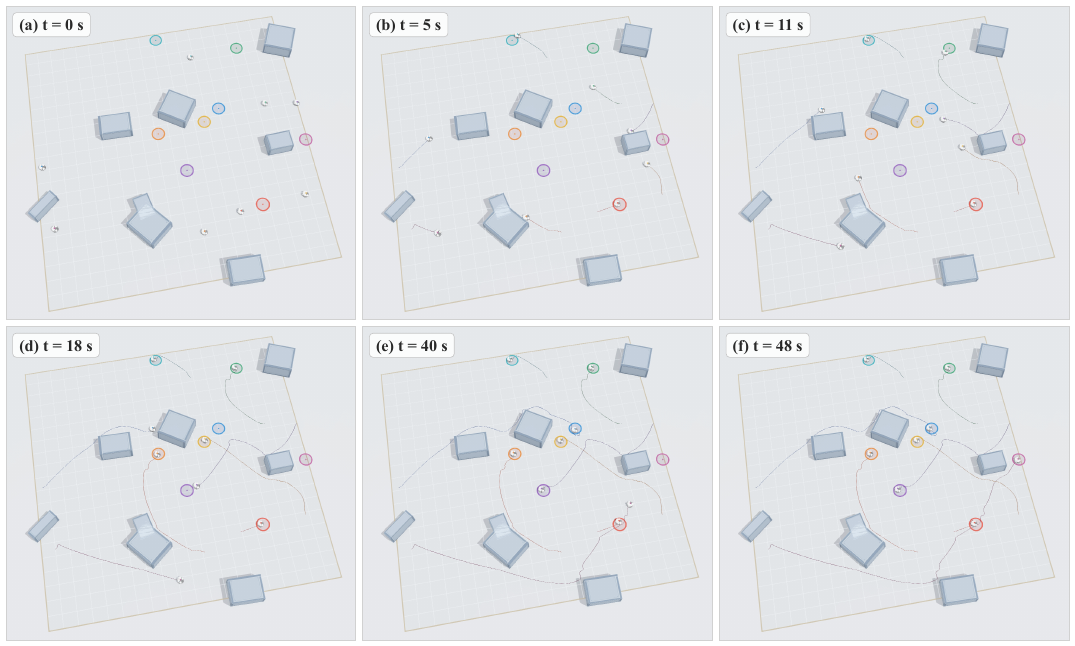}
\caption{Zero-shot execution of FSC-PPO on $8$ Robotino~3 mobile robots in Webots (scenario $59$). Colored curves trace recent robot trajectories and concentric markers indicate assigned goals; all $8$ robots navigate around obstacles without collision and reach their goals by $t=48\text{ s}$, as shown in the supplementary video.}
\label{fig:webots}
\end{figure}

We evaluate zero-shot transfer of the double-integrator policy to $N=8$ Festo Robotino~3 omnidirectional
mobile robots in Webots across $128$ scenarios, where collisions are determined directly by Webots'
rigid-body contact detection excluding floor contacts; detailed simulator and controller settings are
provided in Appendix~\ref{app:webots}.

\begin{table}[!t]
\centering
\caption{Zero-Shot Transfer Results in Webots ($N=8$ Robotino~3 Robots, $8$ Obstacles, $128$ Scenarios). Rates are in \%.}
\label{tab:webots}
\footnotesize\setlength{\tabcolsep}{4pt}
\begin{tabular}{@{}lcccc@{}}
\toprule
Method & Safe Rate & Reach Rate & Success Rate & Team Success \\
\midrule
FSC-PPO & $\mathbf{96.9}$ & $\mathbf{97.0}$ & $\mathbf{93.9}$ & $\mathbf{62.5}$ \\
ORCA & $94.7$ & $95.6$ & $90.6$ & $49.2$ \\
\bottomrule
\end{tabular}
\end{table}

\textbf{(5) FSC-PPO transfers zero-shot to physics-based Robotino~3 simulations and consistently outperforms ORCA.}
As shown in Table~\ref{tab:webots}, under rigid-body dynamics, wheel--floor contact, and discrete LiDAR
sensing, FSC-PPO consistently outperforms ORCA across every metric, achieving higher safety, reach, and
individual success rates, a substantially higher team success rate, and fewer empty-set fallback triggers.
Fig.~\ref{fig:webots} illustrates a representative episode in which all eight robots smoothly negotiate
inter-obstacle passages and mutual crossings with clear physical separation until every robot reaches its
goal, as recorded in the $2\times$-speed supplementary video.

\section{Conclusion}
\label{sec:conclusion}

This paper proposed Feasible-Set-Coordinate Proximal Policy Optimization (FSC-PPO) for safe cooperative
multi-agent navigation under local observations. The method constructs a feasible velocity set online by
intersecting each agent's one-step reachable velocity set with distributed ORCA half-planes, applies a
parameter-free gauge map to biject a fixed latent sampling space onto the interior of the feasible set so
that standard PPO samples and updates directly within the safe region, and handles boundary cases via a
degenerate/empty-set fallback mechanism. Theoretically, we proved problem equivalence before and after
the mapping, established zero-overhead online safety monitoring criteria, and derived a suboptimality
upper bound for the restricted policy class. Experiments across distinct dynamics benchmarks,
large-scale team scenarios, and physics-based Webots robot simulations demonstrate that FSC-PPO
substantially improves task completion and sample efficiency while preserving high safety and zero-shot
scalability. Future work will focus on two
directions: first, developing distributed feasible-velocity-set constructions that remain provably
nonempty and non-degenerate under general constrained dynamics; and second, extending the framework to
three-dimensional spaces, non-holonomic robotic platforms, and complex scenes with non-cooperative
dynamic obstacles.

\appendices
\renewcommand{\thetable}{S-\Roman{table}}
\renewcommand{\theHtable}{S-\Roman{table}}
\renewcommand{\theequation}{S\arabic{equation}}
\renewcommand{\theHequation}{S\arabic{equation}}
\setcounter{equation}{0}

\section{Single-Integrator and Double-Integrator Dynamics}
\label{app:dynamics}

The experiments employ single-integrator ($\ell=0$) and double-integrator ($\ell=1$) dynamics models,
whose state updates, one-step reachable velocity sets, and inverse control maps are given below:

\begin{itemize}
\item \textbf{Single integrator ($\ell=0$):} The state is position
$\boldsymbol{x}_{i,k}=\boldsymbol{p}_{i,k}$, the control input
$\boldsymbol{a}_{i,k}\in\mathcal{A}=[-\bar a,\bar a]^2$ is velocity directly, and the velocity map is
$\phi(\boldsymbol{x}_{i,k},\boldsymbol{a}_{i,k})=\boldsymbol{a}_{i,k}$. The state updates as
\[
\boldsymbol{p}_{i,k+1}=\boldsymbol{p}_{i,k}+\Delta t\,\boldsymbol{a}_{i,k},
\]
with displacement origin $\boldsymbol{q}_{i,k}=\boldsymbol{p}_{i,k}$ and zero-action velocity
$\bar{\boldsymbol{u}}_i=\boldsymbol{0}$. The componentwise velocity bounds are
$\boldsymbol{u}_i^{\min}=-\bar a\boldsymbol{1}$ and $\boldsymbol{u}_i^{\max}=\bar a\boldsymbol{1}$,
yielding the rectangular reachable set $\mathcal{R}_i=[-\bar a,\bar a]^2$, maximum one-step displacement
$\bar d=\sqrt2\,\Delta t\,\bar a$, and inverse control map $\boldsymbol{a}_{i,k}=\boldsymbol{u}_{i,k}$.
\item \textbf{Double integrator ($\ell=1$):} The state is
$\boldsymbol{x}_{i,k}=(\boldsymbol{p}_{i,k},\boldsymbol{u}_{i,k-1})$ (initialized with
$\boldsymbol{u}_{i,-1}=\boldsymbol{0}$), the control input
$\boldsymbol{a}_{i,k}\in\mathcal{A}=[-\bar a,\bar a]^2$ is force, $m$ is mass, and $v_{\max}$ is the
per-component speed limit. Position updates as
$\boldsymbol{p}_{i,k+1}=\boldsymbol{p}_{i,k}+\Delta t\,\boldsymbol{u}_{i,k-1}$, and the velocity map and
update are
\[
\begin{aligned}
\boldsymbol{u}_{i,k}&=\phi(\boldsymbol{x}_{i,k},\boldsymbol{a}_{i,k})\\
&=\operatorname{clip}\big(\boldsymbol{u}_{i,k-1}+\Delta t\,\boldsymbol{a}_{i,k}/m,\,-v_{\max},\,v_{\max}\big),
\end{aligned}
\]
where $\operatorname{clip}$ acts componentwise. The displacement origin is
$\boldsymbol{q}_{i,k}=\boldsymbol{p}_{i,k}+\Delta t\,\boldsymbol{u}_{i,k-1}$ and the zero-action velocity
is $\bar{\boldsymbol{u}}_i=\boldsymbol{u}_{i,k-1}$. Letting $\delta=\Delta t\,\bar a/m$ denote the
maximum one-step velocity change per component, the velocity bounds are
\[
\begin{aligned}
\boldsymbol{u}_i^{\min}&=\max(\boldsymbol{u}_{i,k-1}-\delta\boldsymbol{1},\,-v_{\max}\boldsymbol{1}),\\
\boldsymbol{u}_i^{\max}&=\min(\boldsymbol{u}_{i,k-1}+\delta\boldsymbol{1},\,v_{\max}\boldsymbol{1}),
\end{aligned}
\]
forming the axis-aligned rectangle $\mathcal{R}_i=[\boldsymbol{u}_i^{\min},\boldsymbol{u}_i^{\max}]$ with
$\bar d\le\sqrt2\,\Delta t\,v_{\max}$. For any $\boldsymbol{u}_{i,k}\in\mathcal{R}_i$, the inverse
control input is
$\boldsymbol{a}_{i,k}=m(\boldsymbol{u}_{i,k}-\boldsymbol{u}_{i,k-1})/\Delta t\in\mathcal{A}$.
\end{itemize}

\section{Proofs}
\label{app:proofs}

\subsection{Proof of Lemma~\ref{lem:gauge}}
\label{app:gauge-proof}

\begin{IEEEproof}
For any $\lambda>0$, by~\eqref{eq:15} and~\eqref{eq:16},
$\boldsymbol{c}_i+\boldsymbol{x}/\lambda\in\mathcal{F}_i$ holds if and only if
$\boldsymbol{n}_m\cdot\boldsymbol{x}/\lambda\ge-s_m$, i.e.,
$\lambda\ge(-\boldsymbol{n}_m\cdot\boldsymbol{x})/s_m$, for every constraint row $m$. Hence $\gamma_i$
in~\eqref{eq:17} is the Minkowski functional of $\mathcal{F}_i-\boldsymbol{c}_i$~\cite{tabas2022gauge},
and
\[
\operatorname{int}\mathcal{F}_i
=\{\boldsymbol{u}:\gamma_i(\boldsymbol{u}-\boldsymbol{c}_i)<1\}.
\]
Since $\mathcal{F}_i-\boldsymbol{c}_i$ is a bounded convex set containing the origin in its interior,
$\gamma_i$ is continuous, positively homogeneous, and finite and positive on nonzero vectors. For
$\boldsymbol{z}\in\mathcal{B}\setminus\{\boldsymbol{0}\}$,~\eqref{eq:18} and positive homogeneity yield
\[
\gamma_i(g_i(\boldsymbol{z})-\boldsymbol{c}_i)
=\frac{\|\boldsymbol{z}\|_\infty}{\gamma_i(\boldsymbol{z})}\gamma_i(\boldsymbol{z})
=\|\boldsymbol{z}\|_\infty,
\]
and both sides equal $0$ at $\boldsymbol{z}=\boldsymbol{0}$, proving~\eqref{eq:gauge-level}. Because
$\|\boldsymbol{z}\|_\infty<1$ for $\boldsymbol{z}\in\mathcal{B}$, $g_i$ maps $\mathcal{B}$ into
$\operatorname{int}\mathcal{F}_i$. Its inverse is
\begin{equation}
\begin{gathered}
g_i^{-1}(\boldsymbol{u})
=\frac{\gamma_i(\boldsymbol{u}-\boldsymbol{c}_i)}{\|\boldsymbol{u}-\boldsymbol{c}_i\|_\infty}
(\boldsymbol{u}-\boldsymbol{c}_i),\quad \boldsymbol{u}\ne\boldsymbol{c}_i,\\
g_i^{-1}(\boldsymbol{c}_i)=\boldsymbol{0}.
\end{gathered}
\label{eq:gauge-inverse}
\end{equation}
Direct substitution verifies $g_i\circ g_i^{-1}=\mathrm{id}$ and $g_i^{-1}\circ g_i=\mathrm{id}$. Because
the radial scaling factors are bounded across all directions, both maps are continuous at the center as
well, establishing a homeomorphism.
\end{IEEEproof}

\subsection{Proof of Theorem~\ref{thm:equivalence}}
\label{app:equivalence-proof}

\begin{IEEEproof}
Part~1: On states where $\mathcal{F}_i$ has nonzero area, Lemma~\ref{lem:gauge} implies that $g_i$ and
$g_i^{-1}$ are continuous, so the pushforward $(g_i)_\#$ is a bijection between probability measures on
$\mathcal{B}$ and on $\operatorname{int}\mathcal{F}_i$. On degenerate or empty-set states, $g_i$ is
extended as the constant fallback velocity from~\eqref{eq:19} or~\eqref{eq:21}; every policy in $\Pi_u$
assigns the same velocity there, so any coordinate distribution maps to the corresponding Dirac measure.
Thus the overall policy map is surjective.

Part~2: Conditioned on identical local observation histories, the pushforward definition guarantees
identical control-velocity distributions at every state. By~\eqref{eq:two-problems}, the environment
depends on the policy solely through this control velocity and the fixed inverse map $\phi^{-1}$, so
$\pi_z$ and $\pi_u$ induce identical conditional state transitions. Inducting along the trajectory yields
identical closed-loop trajectory distributions and hence $J(\pi_z)=J(\pi_u)$. Combined with the
surjectivity in Part~1, $(P_z)$ and $(P_u)$ share the same global optimal value and corresponding optimal
policies.

Part~3: On states where $\mathcal{F}_i$ has nonzero area, $g_i$ is a piecewise smooth bijection
independent of $\theta$ with a.e. nonzero Jacobian determinant (see~\eqref{eq:gauge-jacobian}),
permitting the change-of-variables formula~\cite{stolz2024masking}:
\begin{equation}
\pi_{u,\theta}(\boldsymbol{u}_{i,k}\mid \boldsymbol{o}_{i,\le k})
=\pi_\theta\big(g_i^{-1}(\boldsymbol{u}_{i,k})\mid \boldsymbol{o}_{i,\le k}\big)
\left|\det Dg_i^{-1}(\boldsymbol{u}_{i,k})\right|.
\label{eq:policy-density-transform}
\end{equation}
Because $\left|\det Dg_i^{-1}(\boldsymbol{u}_{i,k})\right|$ does not depend on $\theta$, it cancels in
the ratio of new to old policy densities, so $\rho_k(\theta)$ agrees almost everywhere. Given the same
value estimates on the same sampled trajectory, both GAE advantages $\hat A_k$ and the clipped surrogate
objective coincide, making single-step PPO policy-gradient updates identical in latent space and
control-velocity space.
\end{IEEEproof}

\subsection{Derivation of the Differential Entropy Identity}
\label{app:entropy-proof}

\begin{IEEEproof}
Consider a state where $\mathcal{F}_i$ has nonzero area and the relevant differential entropies and
expectations exist. Let $\alpha_i(\boldsymbol{z})=\|\boldsymbol{z}\|_\infty/\gamma_i(\boldsymbol{z})$, so
that $g_i(\boldsymbol{z})=\boldsymbol{c}_i+\alpha_i(\boldsymbol{z})\boldsymbol{z}$. Since $\alpha_i$ is
positively homogeneous of degree zero, $\nabla\alpha_i(\boldsymbol{z})\cdot\boldsymbol{z}=0$ at all
points of differentiability. By the matrix determinant lemma,
\begin{equation}
\begin{aligned}
\det Dg_i(\boldsymbol{z})
&=\det\big(\alpha_i\boldsymbol{I}_2+
\boldsymbol{z}\nabla\alpha_i^{\mathsf T}\big)\\
&=\alpha_i^2\left(1+\frac{\nabla\alpha_i\cdot\boldsymbol{z}}{\alpha_i}\right)
=\alpha_i^2.
\end{aligned}
\label{eq:gauge-jacobian}
\end{equation}
The piecewise boundaries and the origin have measure zero and do not affect the change of variables for
distributions admitting densities. Substituting~\eqref{eq:gauge-jacobian} into the differential entropy
transformation
$\mathcal{H}(\boldsymbol{u}_i)=\mathcal{H}(\boldsymbol{z}_i)+\mathbb{E}\log|\det Dg_i(\boldsymbol{z}_i)|$~\cite{cover2006information}
gives~\eqref{eq:entropy}.
\end{IEEEproof}

\subsection{Proof of Lemma~\ref{lem:actions}}

\begin{IEEEproof}
When $\mathcal{F}_i$ has nonzero area, Lemma~\ref{lem:gauge} gives
$\boldsymbol{u}_i\in\operatorname{int}\mathcal{F}_i$; when $\mathcal{F}_i$ is nonempty and
degenerate,~\eqref{eq:19} gives $\boldsymbol{u}_i\in\mathcal{F}_i$. In both cases,
$\boldsymbol{u}_i\in\mathcal{F}_i\subseteq\mathcal{R}_i$. When $\mathcal{F}_i=\emptyset$, the
optimization domain of~\eqref{eq:21} is $\mathcal{R}_i$. By the definition of $\mathcal{R}_i$
in~\eqref{eq:9}, the recovered input $\boldsymbol{a}_i=\phi^{-1}(\boldsymbol{u}_i)$ belongs to
$\mathcal{A}$.
\end{IEEEproof}

\subsection{Proof of Proposition~\ref{prop:agents}}
\label{app:agent-proof}

\begin{IEEEproof}
Pairs of agents within sensing radius $R$ construct constraints symmetrically
($j\in\mathcal{N}_i\iff i\in\mathcal{N}_j$). First consider such a pair at fixed step $t_k$, abbreviating
$e_{ij}=e_{i\mid j,k}$, $e_{ji}=e_{j\mid i,k}$, $\boldsymbol{q}_i,\boldsymbol{q}_j$, and
$\boldsymbol{u}_i,\boldsymbol{u}_j$. Define
\[
\boldsymbol{v}=\boldsymbol{u}_i-\boldsymbol{u}_j,\qquad
\boldsymbol{y}_{ij}=\bar{\boldsymbol{u}}_i-\bar{\boldsymbol{u}}_j+\boldsymbol{w}_{ij}.
\]
By~\eqref{eq:12},~\eqref{eq:20}, and~\eqref{eq:agent-violation}, the signed residuals satisfy
\[
\begin{aligned}
\boldsymbol{n}_{ij}\cdot(\boldsymbol{u}_i-\bar{\boldsymbol{u}}_i-\tfrac12\boldsymbol{w}_{ij})&\ge-e_{ij},\\
\boldsymbol{n}_{ji}\cdot(\boldsymbol{u}_j-\bar{\boldsymbol{u}}_j-\tfrac12\boldsymbol{w}_{ji})&\ge-e_{ji}.
\end{aligned}
\]
Using $\boldsymbol{w}_{ji}=-\boldsymbol{w}_{ij}$ and $\boldsymbol{n}_{ji}=-\boldsymbol{n}_{ij}$ and
summing the two inequalities gives
\begin{equation}
\boldsymbol{n}_{ij}\cdot(\boldsymbol{v}-\boldsymbol{y}_{ij})
\ge-(e_{ij}+e_{ji}).
\label{eq:sum}
\end{equation}
Let $E=e_{ij}+e_{ji}$ and define the auxiliary relative velocity
$\widehat{\boldsymbol{v}}=\boldsymbol{v}+E\boldsymbol{n}_{ij}$, which satisfies
\[
\boldsymbol{n}_{ij}\cdot(\widehat{\boldsymbol{v}}-\boldsymbol{y}_{ij})\ge 0.
\]
When $\|\boldsymbol{q}_i-\boldsymbol{q}_j\|>R_a$, this half-plane is a supporting half-space of the
convex velocity obstacle, so $\widehat{\boldsymbol{v}}$ lies outside the open velocity
obstacle~\cite{vandenberg2011orca}. Combined with $\Delta t\le\tau$ in~\eqref{eq:sensing-cond},
\[
\|\boldsymbol{q}_i-\boldsymbol{q}_j+s\widehat{\boldsymbol{v}}\|\ge R_a,
\quad 0\le s\le\Delta t.
\]
When $\|\boldsymbol{q}_i-\boldsymbol{q}_j\|=R_a$, the contact branch of Section~\ref{sec:construction}
sets the horizon to $\Delta t$, whose velocity obstacle is the open half-plane
$\{\boldsymbol{v}':\boldsymbol{v}'\cdot(\boldsymbol{q}_j-\boldsymbol{q}_i)>0\}$, and the same
supporting-plane bound holds. By~\eqref{eq:8} and the triangle inequality, for any $t = t_{k+\ell} + s$
with $s \in [0, \Delta t]$,
\begin{equation}
\begin{split}
\|\boldsymbol{p}_i(t) - \boldsymbol{p}_j(t)\|
&= \|\boldsymbol{q}_i - \boldsymbol{q}_j + s \boldsymbol{v}\| \\
&\ge \|\boldsymbol{q}_i - \boldsymbol{q}_j + s \widehat{\boldsymbol{v}}\| - s\|\boldsymbol{v} - \widehat{\boldsymbol{v}}\| \\
&\ge R_a - s E \ge R_a - \Delta t E,
\end{split}
\end{equation}
establishing~\eqref{eq:interagent}.

When both feasible velocity sets are nonempty, including degenerate cases, the mapped or projected
velocities satisfy their respective half-planes, so $E=0$ and the separation remains at least $R_a>2r$.
When at least one agent uses the empty-set fallback and~\eqref{eq:agent-safe-violation} holds, the lower
bound is $R_a-\varepsilon_a=2r$.

For any pair outside sensing radius $R$ at step $t_k$,
$\|\boldsymbol{p}_{i,k} - \boldsymbol{p}_{j,k}\| > R$ and no constraint is constructed, so
$e_{i\mid j,k}=e_{j\mid i,k}=0$. By Lemma~\ref{lem:actions}, each agent moves by at most
$(\ell+1)\bar d$ from $t_k$ to $t_{k+\ell+1}$; together with $R\ge R_a+2(\ell+1)\bar d$
in~\eqref{eq:sensing-cond}, $\|\boldsymbol{p}_i(t) - \boldsymbol{p}_j(t)\| > R - 2(\ell+1)\bar d \ge R_a$
for all $t\in[t_k,t_{k+\ell+1}]$, and in particular on $[t_{k+\ell},t_{k+\ell+1}]$,
so~\eqref{eq:interagent} holds as well.
\end{IEEEproof}

\subsection{Proof of Proposition~\ref{prop:obstacles}}
\label{app:obstacle-proof}

\begin{IEEEproof}
We first prove the return-point distance bound. Fix $\boldsymbol{o}\in\mathcal{L}_{i,k}$ and let
$e=e_{i|o,k}$. By~\eqref{eq:13}, unit normality, and the violation definition, the auxiliary velocity
\[
\widehat{\boldsymbol{u}}=\boldsymbol{u}_{i,k}+e\boldsymbol{n}_{io,k}
\]
belongs to $\mathcal{H}_{i|o,k}$. By~\eqref{eq:lidar-cond}(i),
$\|\boldsymbol{q}_{i,k}-\boldsymbol{o}\|>\rho_o$. Because the return point is static and agent $i$ takes
full avoidance responsibility, the ORCA supporting half-plane argument~\cite{vandenberg2011orca} gives
\[
\|\boldsymbol{q}_{i,k}+s\widehat{\boldsymbol{u}}-\boldsymbol{o}\|\ge\rho_o,
\quad 0\le s\le\Delta t.
\]
By the triangle inequality,
\[
\|\boldsymbol{q}_{i,k}+s\boldsymbol{u}_{i,k}-\boldsymbol{o}\|
\ge\rho_o-se\ge\rho_o-\Delta t\,e\ge\rho_o-\xi_{i,k},
\]
yielding~\eqref{eq:return-point-bound}.

Next we establish collision avoidance with the true obstacle $\mathcal{O}$. When
$\mathcal{F}_{i,k}\neq\emptyset$, all obstacle half-planes are satisfied so $\xi_{i,k}=0$,
and~\eqref{eq:lidar-cond}(ii) coincides with~\eqref{eq:robust-obstacle-coverage} at $\xi_{i,k}=0$. It
therefore suffices to prove the claim uniformly under $0\le\xi_{i,k}\le\varepsilon_o$
and~\eqref{eq:robust-obstacle-coverage}. Let $D=\rho_o-\xi_{i,k}\ge r$. For any
$\boldsymbol{y}\in\partial\mathcal{O}$, consider three cases:

If $\boldsymbol{y}\notin\Gamma_i$, since the one-step displacement is at most $\bar d$,
\[
\|\boldsymbol{p}_i(t)-\boldsymbol{y}\|
\ge\|\boldsymbol{q}_{i,k}-\boldsymbol{y}\|-\bar d>r.
\]
If condition~(a) holds, the return-point distance bound implies
\[
\|\boldsymbol{p}_i(t)-\boldsymbol{y}\|
\ge D-(\varepsilon_o-\xi_{i,k})=r.
\]
If condition~(b) holds, set $\boldsymbol{o}$ as the origin and align the horizontal axis with
$[\boldsymbol{o},\boldsymbol{o}']$, letting $\Delta=\|\boldsymbol{o}-\boldsymbol{o}'\|$ and
$\boldsymbol{p}_i(t)=(x,h)$. If $x\notin[0,\Delta]$, the distance to the segment equals the distance to
an endpoint, which is at least $D$. If $x\in[0,\Delta]$, both endpoints lie at distance at least $D$, so
\begin{equation}
\begin{aligned}
h^2&\ge D^2-\min\{x^2,(\Delta-x)^2\}\\
&\ge D^2-\frac{\Delta^2}{4}\ge r^2,
\end{aligned}
\label{eq:obstacle-segment-proof}
\end{equation}
where the last inequality follows from~\eqref{eq:robust-obstacle-coverage}. Thus every boundary point of
$\mathcal{O}$ remains at distance at least $r$ from $\boldsymbol{p}_i(t)$. Since $r>0$, the displacement
origin lies outside $\mathcal{O}$, and the trajectory is continuous, it cannot cross
$\partial\mathcal{O}$ into $\mathcal{O}$, establishing~\eqref{eq:obstacle-safety}.

If $\mathcal{L}_{i,k}=\emptyset$, then $\xi_{i,k}=0$, and the boundary-coverage condition holds only when
$\Gamma_i=\emptyset$, which falls directly under the first case. The argument applies equally to
degenerate nonempty sets and to empty-set fallbacks with zero obstacle violation, without requiring
$\mathcal{F}_{i,k}$ itself to be nonempty.
\end{IEEEproof}

\subsection{Proof of Proposition~\ref{prop:conservatism}}

\begin{IEEEproof}
For the single integrator, $\boldsymbol{p}_i=\boldsymbol{q}_i$, and both zero-action velocities and the
relative reference velocity are $\boldsymbol{0}$. Since $d<R$, we have $j\in\mathcal{N}_i$. Let
$\boldsymbol{e}=\boldsymbol{q}_j-\boldsymbol{q}_i=(d,0)$; because $d>R_a$, the time horizon is $\tau$ and
\[
\mathrm{VO}_{i|j}=\bigcup_{s\in(0,\tau]}\mathcal{D}(\boldsymbol{e}/s,R_a/s).
\]
The boundary point closest to the origin is $((d-R_a)/\tau,0)$, giving
$\boldsymbol{w}_{ij}=((d-R_a)/\tau,0)$ and $\boldsymbol{n}_{ij}=(-1,0)$. Constraint~\eqref{eq:12} reduces
to $u_x\le(d-R_a)/(2\tau)$. Since $d<R_a+2\tau\bar a$, this upper bound is strictly less than $\bar a$,
so $(\bar a,0)\notin\mathcal{H}_{i|j}$ and hence $(\bar a,0)\notin\mathcal{F}_i$. On the other hand,
choosing identical velocities keeps the separation constant at $d>R_a>2r$, satisfying all constraints of
optimization problem~\eqref{eq:3}.
\end{IEEEproof}

\subsection{Proof of Theorem~\ref{thm:slowdown}}
\label{app:slowdown-proof}

\begin{IEEEproof}
Let $\boldsymbol{u}_{i,k}$ be the control velocity of agent $i$ at step $k$ under $\pi$, and abbreviate
$\eta_a=\eta_a(\pi)$, $\eta_o=\eta_o(\pi)$.

\textit{Construction.} For the single integrator, define $\tilde\pi$ to output
$\tilde{\boldsymbol{u}}_{i,n}=\boldsymbol{u}_{i,k}/m$ at steps $n=mk+s$ ($s=0,\dots,m-1$), where
$\boldsymbol{u}_{i,k}$ is computed by $\pi$ from the observation at step $mk$. Since
$\tilde{\boldsymbol{p}}_{i,mk}=\boldsymbol{p}_{i,k}$, this observation matches that of $\pi$ at step $k$,
and $\tilde{\boldsymbol{p}}_i(t)=\boldsymbol{p}_i(t/m)$ traces the exact same polyline. For the double
integrator, position updates using the previous velocity: at $k=0$, $\tilde\pi$ computes
$\boldsymbol{u}_{i,0}$ from the initial state $(\boldsymbol{p}_{i,0},\boldsymbol{0})$ at $n=0$; for
$k\ge 1$, at step $n=m(k-1)+1$ it observes $(\boldsymbol{p}_{i,k},\boldsymbol{u}_{i,k-1}/m)$, rescales
the velocity feature by $m$ to compute $\boldsymbol{u}_{i,k}$ via $\pi$, and applies
$\tilde{\boldsymbol{u}}_{i,n}=\boldsymbol{u}_{i,k}/m$ for $n=mk,\dots,mk+m-1$. The resulting trajectory
follows the same polyline shifted by one step. Because $\tilde\pi$ uses only local observation histories
and a substep counter, it remains a parameter-shared decentralized policy. Since all agents slow down
synchronously, every displacement origin $\tilde{\boldsymbol{q}}_{i,n}$ lies on the original trajectory
at a common time, satisfying
$\|\tilde{\boldsymbol{q}}_{i,n}-\tilde{\boldsymbol{q}}_{j,n}\|\ge R_a+\eta_a$ and
$\operatorname{dist}(\tilde{\boldsymbol{q}}_{i,n},\mathcal{O})\ge\rho_o+\eta_o$.

\textit{Dynamic feasibility.} For the single integrator,
$\|\tilde{\boldsymbol{u}}_{i,n}\|_\infty\le\bar a/m$. For the double integrator,
$\|\tilde{\boldsymbol{u}}_{i,n}\|_\infty\le v_{\max}/m$, and consecutive velocity changes are nonzero
only at $n=mk$, where $(\boldsymbol{u}_{i,k}-\boldsymbol{u}_{i,k-1})/m$ has componentwise magnitude at
most $\delta/m$. Since $m\ge 2$, $\tilde{\boldsymbol{u}}_{i,n}\in\operatorname{int}\mathcal{R}_i$.
Setting $(V,\Delta)=(0,\bar a)$ for the single integrator and $(V,\Delta)=(v_{\max},\delta)$ for the
double integrator gives $\kappa=\sqrt2\,\tau(V+\Delta)$ and
\begin{equation}
\|\tilde{\boldsymbol{u}}_{i,n}-\bar{\boldsymbol{u}}_i\|\le\frac{\sqrt2\,\Delta}{m},\qquad \|\bar{\boldsymbol{u}}_i\|\le\frac{\sqrt2\,V}{m},
\label{eq:slow-speed}
\end{equation}
using $\bar{\boldsymbol{u}}_i=\boldsymbol{0}$ (single integrator) and
$\bar{\boldsymbol{u}}_i=\tilde{\boldsymbol{u}}_{i,n-1}$ (double integrator).

\textit{Inactive neighbor constraints.} For $j\in\mathcal{N}_i$,
$d=\|\tilde{\boldsymbol{q}}_{j,n}-\tilde{\boldsymbol{q}}_{i,n}\|\ge R_a+\eta_a>R_a$, so the horizon is
$\tau$. By~\eqref{eq:10},
$\mathrm{VO}_{i|j}=\bigcup_{t\in(0,\tau]}\mathcal{D}\big((\tilde{\boldsymbol{q}}_j-\tilde{\boldsymbol{q}}_i)/t,\ R_a/t\big)$,
whose distance from the origin is $(d-R_a)/\tau$. Letting
$\boldsymbol{v}_r=\bar{\boldsymbol{u}}_i-\bar{\boldsymbol{u}}_j$,~\eqref{eq:slow-speed} yields
$\|\boldsymbol{v}_r\|\le 2\sqrt2\,V/m\le 2\kappa/(\tau m)<\eta_a/\tau$, so
$\boldsymbol{v}_r\notin\mathrm{VO}_{i|j}$,
$\boldsymbol{n}_{ij}=-\boldsymbol{w}_{ij}/\|\boldsymbol{w}_{ij}\|$, and
\begin{equation}
\|\boldsymbol{w}_{ij}\|=\operatorname{dist}(\boldsymbol{v}_r,\mathrm{VO}_{i|j})\ge\frac{d-R_a}{\tau}-\|\boldsymbol{v}_r\|\ge\frac{\eta_a}{\tau}-\|\bar{\boldsymbol{u}}_i\|-\|\bar{\boldsymbol{u}}_j\|.
\end{equation}
Constraint~\eqref{eq:12} is equivalent to
$(-\boldsymbol{n}_{ij})\cdot(\boldsymbol{u}-\bar{\boldsymbol{u}}_i)\le\tfrac12\|\boldsymbol{w}_{ij}\|$.
By~\eqref{eq:slow-speed} and $m>2\kappa/\eta_a$,
\begin{equation}
\|\tilde{\boldsymbol{u}}_{i,n}-\bar{\boldsymbol{u}}_i\|+\tfrac12\big(\|\bar{\boldsymbol{u}}_i\|+\|\bar{\boldsymbol{u}}_j\|\big)\le\frac{\sqrt2\,(\Delta+V)}{m}=\frac{\kappa}{\tau m}<\frac{\eta_a}{2\tau},
\end{equation}
so $\tilde{\boldsymbol{u}}_{i,n}$ strictly satisfies~\eqref{eq:12}.

\textit{Inactive obstacle constraints.} Since every $\boldsymbol{o}\in\mathcal{L}_i$ lies on
$\partial\mathcal{O}$, $\|\boldsymbol{o}-\tilde{\boldsymbol{q}}_{i,n}\|\ge\rho_o+\eta_o$. Analogously,
for~\eqref{eq:13} the relative reference velocity is $\bar{\boldsymbol{u}}_i$,
$\boldsymbol{n}_{io}=-\boldsymbol{w}_{io}/\|\boldsymbol{w}_{io}\|$,
$\|\boldsymbol{w}_{io}\|\ge\eta_o/\tau-\|\bar{\boldsymbol{u}}_i\|$, and~\eqref{eq:13} is equivalent to
$(-\boldsymbol{n}_{io})\cdot(\boldsymbol{u}-\bar{\boldsymbol{u}}_i)\le\|\boldsymbol{w}_{io}\|$.
By~\eqref{eq:slow-speed} and $m>\kappa/\eta_o$,
$\|\tilde{\boldsymbol{u}}_{i,n}-\bar{\boldsymbol{u}}_i\|+\|\bar{\boldsymbol{u}}_i\|\le\kappa/(\tau m)<\eta_o/\tau$,
so $\tilde{\boldsymbol{u}}_{i,n}$ strictly satisfies~\eqref{eq:13}.

\textit{Membership in $\Pi_u$.} Combining the above, $\tilde{\boldsymbol{u}}_{i,n}$ strictly satisfies
every constraint defining $\mathcal{F}_i$, so
$\tilde{\boldsymbol{u}}_{i,n}\in\operatorname{int}\mathcal{F}_i$, $\mathcal{F}_i$ has nonzero area, and
$\tilde\pi\in\Pi_u$.

\textit{Arrival time and return.} If $K_i(\pi)=0$, then
$\tilde{\boldsymbol{p}}_{i,0}=\boldsymbol{p}_{i,0}$ and $K_i(\tilde\pi)=0=mK_i(\pi)$. If $K_i(\pi)\ge 1$,
then $\tilde{\boldsymbol{p}}_{i,mK_i}=\boldsymbol{p}_{i,K_i}$ for the single integrator and
$\tilde{\boldsymbol{p}}_{i,m(K_i-1)+1}=\boldsymbol{p}_{i,K_i}$ for the double integrator (where
$m(K_i-1)+1<mK_i$ since $m\ge 2$); hence $K_i(\tilde\pi)\le mK_i(\pi)$ in all cases. If agent $i$ remains
inside the convex $\epsilon$-ball around $\boldsymbol{g}_i$ for all $k\ge K_i$ under $\pi$, the slowed
polyline also remains inside this ball from at latest step $mK_i$ onward, giving
$G_i(\tilde\pi)\ge\lambda_{\mathrm{goal}}\gamma^{mK_i}/(1-\gamma)=\gamma^{(m-1)K_i}G_i(\pi)$.
\end{IEEEproof}

\subsection{Persistent Non-Emptiness for Obstacle-Free Single Integrators}
\label{app:single-proof}

\begin{theorem}[Single Integrator]
\label{thm:single-integrator}
For single-integrator dynamics in an obstacle-free environment satisfying~\eqref{eq:sensing-cond}
and~\eqref{eq:init-cond}, under any sequence of policy outputs the feasible velocity set
$\mathcal{F}_{i,k}$ is nonempty for all agents and all steps $k$, and
$\|\boldsymbol{p}_i(t)-\boldsymbol{p}_j(t)\|\ge R_a$ holds for all $t\ge 0$ and all $i\neq j$.
\end{theorem}

\begin{IEEEproof}
For the single integrator, $\ell=0$, $\boldsymbol{q}_i=\boldsymbol{p}_i$, and
$\bar{\boldsymbol{u}}_i=\boldsymbol{0}\in\mathcal{R}_i$. We proceed by induction on $k$. At
$k=0$,~\eqref{eq:init-cond} ensures pairwise separation at least $R_a$. Assume the separation is at least
$R_a$ at step $t_k$, and fix $j\in\mathcal{N}_i$ with $\boldsymbol{e}=\boldsymbol{q}_j-\boldsymbol{q}_i$.

Case~1: $\|\boldsymbol{e}\|>R_a$. The relative reference velocity $\boldsymbol{0}$ lies outside
$\mathrm{VO}_{i|j}$, $\boldsymbol{w}_{ij}$ points from $\boldsymbol{0}$ to $\mathrm{VO}_{i|j}$, and
$\boldsymbol{n}_{ij}=-\boldsymbol{w}_{ij}/\|\boldsymbol{w}_{ij}\|$. Evaluating the left-hand side
of~\eqref{eq:12} at $\boldsymbol{u}=\boldsymbol{0}$ yields $\tfrac12\|\boldsymbol{w}_{ij}\|>0$, so
$\boldsymbol{0}\in\mathcal{H}_{i|j}$.

Case~2: $\|\boldsymbol{e}\|=R_a$. The horizon is $\Delta t$, the velocity obstacle is the open half-plane
$\{\boldsymbol{v}:\boldsymbol{v}\cdot\boldsymbol{e}>0\}$ with $\boldsymbol{0}$ on its boundary,
$\boldsymbol{w}_{ij}=\boldsymbol{0}$, and $\boldsymbol{n}_{ij}=-\boldsymbol{e}/R_a$.
Constraint~\eqref{eq:12} becomes $\boldsymbol{u}\cdot\boldsymbol{e}\le 0$, which $\boldsymbol{0}$ also
satisfies.

Hence $\boldsymbol{0}\in\mathcal{F}_{i,k}$ for all $i$, so every feasible velocity set is nonempty. By
the zero-violation case of Proposition~\ref{prop:agents},
$\|\boldsymbol{p}_i(t)-\boldsymbol{p}_j(t)\|\ge R_a$ for all $t\in[t_k,t_{k+1}]$, completing the
induction.
\end{IEEEproof}

\begin{remark}
When obstacle constraints are additionally present and satisfy~\eqref{eq:lidar-cond}(i), namely
$\|\boldsymbol{q}_{i,k}-\boldsymbol{o}\|>\rho_o$, the origin likewise lies outside
$\mathrm{VO}_{i\mid o}$; substituting $\boldsymbol{u}=\boldsymbol{0}$ into~\eqref{eq:13} yields
$\boldsymbol{n}_{io}\cdot(-\boldsymbol{w}_{io})=\|\boldsymbol{w}_{io}\|>0$, so
$\boldsymbol{0}\in\mathcal{H}_{i\mid o}$ and the single-integrator feasible velocity set remains
nonempty. By contrast, for the double integrator the zero-action velocity is the current velocity
$\bar{\boldsymbol{u}}_i = \boldsymbol{u}_{i,k-1}$ rather than $\boldsymbol{0}$, and one-step velocity
changes are bounded by the acceleration limit $\delta$. When conflicting avoidance directions from
multiple neighbors or obstacles exceed the braking boundary of $\mathcal{R}_i$, $\mathcal{F}_i$ can
become transiently empty and invoke fallback~\eqref{eq:21}.
\end{remark}

\section{Hyperparameter Settings}
\label{app:hyperparameters}

Table~\ref{tab:1} lists the environment parameters. Table~\ref{tab:5} lists the feasible-velocity-set and
gauge-map parameters shared by FSC-PPO and ORCA. Table~\ref{tab:6} lists the network and training
hyperparameters of FSC-PPO. Table~\ref{tab:7} lists the hyperparameters of InforMARL and
InforMARL-Lagrangian, and Table~\ref{tab:8} summarizes the training configuration of the pre-trained
GCBF+ models.

\begin{table}[!t]
\centering
\caption{Environment Parameters}
\label{tab:1}
\footnotesize\setlength{\tabcolsep}{4pt}
\begin{tabularx}{\columnwidth}{@{}>{\raggedright\arraybackslash}Xccc@{}}
\toprule
Parameter & Symbol & Single Integrator & Double Integrator \\
\midrule
Agent radius & $r$ & $0.05$ m & $0.05$ m \\
Sensing radius & $R$ & $0.5$ m & $0.5$ m \\
Number of LiDAR rays & $n_r$ & $32$ & $32$ \\
Time step & $\Delta t$ & $0.03$ s & $0.03$ s \\
Control input & $\boldsymbol{a}$ & Velocity & Force \\
Control input bound & $\bar a$ & $1$ m/s & $1$ \\
Mass & $m$ & --- & $0.1$ \\
Per-component speed limit & $v_{\max}$ & --- & $0.5$ m/s \\
Max one-step velocity change & $\delta$ & --- & $0.3$ m/s \\
Goal tolerance & $\epsilon$ & $0.1$ m & $0.1$ m \\
Number of agents & $N$ & $8$ & $8$ \\
Number of obstacles & --- & $8$ & $8$ \\
Region side length & --- & $4$ m & $4$ m \\
Obstacle side length & --- & $[0.1,0.6]$ m & $[0.1,0.5]$ m \\
Episode length & $T$ & $256$ & $256$ \\
\bottomrule
\end{tabularx}
\end{table}

\begin{table}[!t]
\centering
\caption{Feasible Velocity Set and Gauge Map Parameters (Shared by FSC-PPO and ORCA)}
\label{tab:5}
\footnotesize\setlength{\tabcolsep}{4pt}\renewcommand{\arraystretch}{1.02}
\begin{tabularx}{\columnwidth}{@{}>{\raggedright\arraybackslash}Xcc@{}}
\toprule
Parameter & Symbol & Value \\
\midrule
ORCA time horizon & $\tau$ & $0.35$ s \\
Inter-agent safety margin & $\varepsilon_a$ & $3$ mm \\
Return-point disc radius & $\varepsilon_o$ & $8$ mm \\
Minimum center-to-edge distance & $\varepsilon_c$ & $0.01$ m/s \\
Return points selected per scan & $n_o$ & $8$ \\
Number of retained scans & $H$ & $4$ \\
Return-point deduplication threshold & --- & $2$ mm \\
Obstacle constraint priority weight & $\kappa$ & $100$ \\
Nearest neighbors constrained (scale tests) & $M$ & $32$ \\
\bottomrule
\end{tabularx}
\end{table}

\begin{table}[!t]
\centering
\caption{Network and Training Hyperparameters of FSC-PPO}
\label{tab:6}
\footnotesize\setlength{\tabcolsep}{4pt}\renewcommand{\arraystretch}{1.02}
\begin{tabularx}{\columnwidth}{@{}>{\raggedright\arraybackslash}Xc@{}}
\toprule
Parameter & Value \\
\midrule
GAT layers / attention heads & $2$ / $3$ \\
GAT hidden widths & $32$, $64$ \\
Hidden width (FC, GRU) & $64$ \\
Value-network radial directions $K$ & $16$ \\
$\gamma$ / GAE parameter & $0.99$ / $0.95$ \\
PPO clip parameter $\varepsilon$ & $0.2$ \\
Entropy coefficient $c_{\mathcal{H}}$ & $0.01$ \\
Value loss coefficient & $0.5$ \\
Learning rate (policy / value) & $3\times10^{-4}$ / $10^{-3}$ \\
Optimizer & Adam \\
Max gradient norm & $2.0$ \\
PPO epochs / minibatch size & $2$ / $2048$ \\
Truncated BPTT length & $16$ \\
Parallel environments / rollout steps per env & $128$ / $128$ \\
Environment steps per update & $16384$ \\
Total training updates & $8000$ \\
\bottomrule
\end{tabularx}
\end{table}

\begin{table}[!t]
\centering
\caption{Hyperparameters of InforMARL and InforMARL-Lagrangian}
\label{tab:7}
\footnotesize\setlength{\tabcolsep}{4pt}\renewcommand{\arraystretch}{1.02}
\begin{tabularx}{\columnwidth}{@{}>{\raggedright\arraybackslash}Xcc@{}}
\toprule
Parameter & InforMARL & InforMARL-Lagrangian \\
\midrule
GNN layers (policy / value) & $2$ / $2$ & $2$ / $2$ \\
GNN layers (cost value) & --- & $1$ \\
Hidden width (FC, GRU) & $64$ & $64$ \\
$\gamma$ / GAE parameter & $0.99$ / $0.95$ & $0.99$ / $0.95$ \\
PPO clip parameter $\varepsilon$ & $0.25$ & $0.25$ \\
Entropy coefficient $c_{\mathcal{H}}$ & $0.01$ & $0.01$ \\
Learning rate (policy / value) & $3\times10^{-4}$ / $10^{-3}$ & $3\times10^{-4}$ / $10^{-3}$ \\
Learning rate (cost value) & --- & $10^{-3}$ \\
Optimizer & Adam & Adam \\
Max gradient norm & $2.0$ & $2.0$ \\
PPO epochs / minibatch size & $1$ / $16384$ & $1$ / $16384$ \\
Truncated BPTT length & $16$ & $16$ \\
Parallel environments / rollout steps per env & $128$ / $256$ & $128$ / $256$ \\
Environment steps per update & $32768$ & $32768$ \\
Total training updates & $8000$ & $8000$ \\
Collision reward weight & $5.0$ (also $1.0$, $0.2$) & $0$ \\
Initial Lagrangian multiplier & --- & $0.5$ (also $0.1$, $2.0$) \\
Multiplier learning rate & --- & $10^{-7}$ \\
\bottomrule
\end{tabularx}
\end{table}

\begin{table}[!t]
\centering
\caption{Training Configuration of Pre-Trained GCBF+ Models}
\label{tab:8}
\footnotesize\setlength{\tabcolsep}{4pt}\renewcommand{\arraystretch}{1.02}
\begin{tabularx}{\columnwidth}{@{}>{\raggedright\arraybackslash}Xcc@{}}
\toprule
Parameter & Single Integrator & Double Integrator \\
\midrule
Number of training agents & $8$ & $8$ \\
GNN layers & $1$ & $1$ \\
Learning rate (policy / barrier) & $10^{-5}$ / $10^{-5}$ & $10^{-5}$ / $10^{-5}$ \\
Batch size / buffer size & $256$ / $512$ & $256$ / $512$ \\
Lookahead steps for safety labeling & $1$ & $32$ \\
Barrier coefficient $\alpha$ & $1.0$ & $1.0$ \\
Loss weights (control / unsafe) & $10^{-4}$ / $1$ & $10^{-4}$ / $1$ \\
Loss weights (safe / barrier derivative) & $1$ / $0.01$ & $1$ / $0.01$ \\
Max gradient norm & $2.0$ & $2.0$ \\
Parallel environments & $16$ & $16$ \\
Training steps & $1000$ & $1000$ \\
\bottomrule
\end{tabularx}
\end{table}

\section{Complete Scale Generalization Results}
\label{app:scale}

Tables~\ref{tab:9} and~\ref{tab:10} present the complete scale generalization results for
Section~\ref{sec:scale}, including all configurations of both RL baselines.

\begin{table*}[!t]
\centering
\caption{Scale Generalization Results on the Double Integrator (Obstacle-Free, $8\text{ m}\times 8\text{ m}$ Region, $32$ Scenarios per Scale, $4096$ Steps per Episode). Rates are in \%; multi-seed methods report mean $\pm$ std over $3$ seeds, and others are single models.}
\label{tab:9}
\scriptsize\setlength{\tabcolsep}{3pt}\renewcommand{\arraystretch}{0.95}
\begin{tabular}{@{}llcccccc@{}}
\toprule
Method & Metric & $N=8$ & $N=16$ & $N=32$ & $N=64$ & $N=128$ & $N=256$ \\
\midrule
FSC-PPO & Safe Rate & $100.0\pm0.0$ & $100.0\pm0.0$ & $100.0\pm0.0$ & $100.0\pm0.0$ & $100.0\pm0.0$ & $100.0\pm0.0$ \\
 & Reach Rate & $100.0\pm0.0$ & $100.0\pm0.0$ & $100.0\pm0.0$ & $100.0\pm0.0$ & $100.0\pm0.0$ & $100.0\pm0.0$ \\
 & Team Success & $100.0\pm0.0$ & $100.0\pm0.0$ & $100.0\pm0.0$ & $100.0\pm0.0$ & $100.0\pm0.0$ & $100.0\pm0.0$ \\
\midrule
InforMARL ($5.0$) & Safe Rate & $99.7\pm0.4$ & $99.3\pm0.5$ & $97.1\pm0.2$ & $90.2\pm1.3$ & $67.8\pm3.9$ & $24.5\pm5.7$ \\
 & Reach Rate & $99.1\pm0.7$ & $96.5\pm0.7$ & $90.6\pm1.3$ & $78.3\pm1.9$ & $56.0\pm0.9$ & $22.6\pm3.9$ \\
 & Team Success & $92.7\pm5.9$ & $60.4\pm10.6$ & $2.1\pm1.5$ & $0.0\pm0.0$ & $0.0\pm0.0$ & $0.0\pm0.0$ \\
\midrule
InforMARL ($1.0$) & Safe Rate & $99.2$ & $96.7$ & $91.0$ & $80.3$ & $46.6$ & $12.4$ \\
 & Reach Rate & $99.2$ & $98.0$ & $93.0$ & $82.9$ & $60.2$ & $25.2$ \\
 & Team Success & $93.8$ & $53.1$ & $3.1$ & $0.0$ & $0.0$ & $0.0$ \\
\midrule
InforMARL ($0.2$) & Safe Rate & $91.8$ & $79.7$ & $62.0$ & $34.1$ & $12.7$ & $3.0$ \\
 & Reach Rate & $100.0$ & $100.0$ & $100.0$ & $100.0$ & $100.0$ & $100.0$ \\
 & Team Success & $71.9$ & $18.8$ & $0.0$ & $0.0$ & $0.0$ & $0.0$ \\
\midrule
InforMARL-Lagrangian ($0.5$) & Safe Rate & $99.5\pm0.4$ & $97.8\pm1.3$ & $94.2\pm2.4$ & $82.9\pm9.3$ & $52.0\pm16.4$ & $16.2\pm8.2$ \\
 & Reach Rate & $97.1\pm3.8$ & $94.3\pm5.7$ & $89.1\pm8.4$ & $80.5\pm11.1$ & $64.4\pm12.6$ & $36.8\pm11.1$ \\
 & Team Success & $81.2\pm22.1$ & $50.0\pm29.4$ & $6.2\pm5.1$ & $0.0\pm0.0$ & $0.0\pm0.0$ & $0.0\pm0.0$ \\
\midrule
InforMARL-Lagrangian ($0.1$) & Safe Rate & $84.8$ & $68.0$ & $45.0$ & $22.3$ & $8.4$ & $2.1$ \\
 & Reach Rate & $100.0$ & $100.0$ & $100.0$ & $100.0$ & $100.0$ & $100.0$ \\
 & Team Success & $56.2$ & $9.4$ & $0.0$ & $0.0$ & $0.0$ & $0.0$ \\
\midrule
InforMARL-Lagrangian ($2.0$) & Safe Rate & $99.2$ & $96.5$ & $91.9$ & $81.3$ & $55.6$ & $23.9$ \\
 & Reach Rate & $59.8$ & $52.1$ & $46.7$ & $40.4$ & $30.2$ & $16.8$ \\
 & Team Success & $3.1$ & $0.0$ & $0.0$ & $0.0$ & $0.0$ & $0.0$ \\
\midrule
GCBF+ & Safe Rate & $100.0$ & $100.0$ & $100.0$ & $100.0$ & $99.9$ & $99.5$ \\
 & Reach Rate & $100.0$ & $100.0$ & $99.6$ & $99.0$ & $97.9$ & $92.6$ \\
 & Team Success & $100.0$ & $100.0$ & $93.8$ & $68.8$ & $12.5$ & $0.0$ \\
\midrule
ORCA & Safe Rate & $100.0$ & $100.0$ & $100.0$ & $100.0$ & $100.0$ & $100.0$ \\
 & Reach Rate & $100.0$ & $100.0$ & $100.0$ & $100.0$ & $100.0$ & $100.0$ \\
 & Team Success & $100.0$ & $100.0$ & $100.0$ & $100.0$ & $100.0$ & $96.9$ \\
\bottomrule
\end{tabular}
\vspace{1em}
\caption{Scale Generalization Results on the Single Integrator (Obstacle-Free, $8\text{ m}\times 8\text{ m}$ Region, $32$ Scenarios per Scale, $4096$ Steps per Episode). Rates are in \%; multi-seed methods report mean $\pm$ std over $3$ seeds, and others are single models.}
\label{tab:10}
\scriptsize\setlength{\tabcolsep}{3pt}\renewcommand{\arraystretch}{0.95}
\begin{tabular}{@{}llcccccc@{}}
\toprule
Method & Metric & $N=8$ & $N=16$ & $N=32$ & $N=64$ & $N=128$ & $N=256$ \\
\midrule
FSC-PPO & Safe Rate & $100.0\pm0.0$ & $100.0\pm0.0$ & $100.0\pm0.0$ & $100.0\pm0.0$ & $100.0\pm0.0$ & $100.0\pm0.0$ \\
 & Reach Rate & $100.0\pm0.0$ & $99.7\pm0.4$ & $99.7\pm0.4$ & $99.2\pm1.1$ & $98.3\pm2.3$ & $97.1\pm3.5$ \\
 & Team Success & $100.0\pm0.0$ & $95.8\pm5.9$ & $92.7\pm10.3$ & $75.0\pm33.2$ & $61.5\pm43.6$ & $42.7\pm33.3$ \\
\midrule
InforMARL ($5.0$) & Safe Rate & $100.0\pm0.0$ & $98.6\pm0.8$ & $95.1\pm0.9$ & $85.7\pm3.9$ & $57.7\pm7.8$ & $19.0\pm4.9$ \\
 & Reach Rate & $99.5\pm0.2$ & $97.7\pm0.4$ & $92.4\pm0.5$ & $80.6\pm1.1$ & $64.2\pm1.1$ & $35.9\pm4.1$ \\
 & Team Success & $95.8\pm1.5$ & $58.3\pm2.9$ & $2.1\pm1.5$ & $0.0\pm0.0$ & $0.0\pm0.0$ & $0.0\pm0.0$ \\
\midrule
InforMARL ($1.0$) & Safe Rate & $98.0$ & $93.8$ & $82.7$ & $62.7$ & $33.4$ & $10.7$ \\
 & Reach Rate & $100.0$ & $99.8$ & $98.5$ & $94.7$ & $85.8$ & $73.0$ \\
 & Team Success & $93.8$ & $62.5$ & $6.2$ & $0.0$ & $0.0$ & $0.0$ \\
\midrule
InforMARL ($0.2$) & Safe Rate & $87.5$ & $74.4$ & $53.8$ & $31.8$ & $11.1$ & $3.1$ \\
 & Reach Rate & $100.0$ & $100.0$ & $100.0$ & $100.0$ & $100.0$ & $100.0$ \\
 & Team Success & $59.4$ & $15.6$ & $0.0$ & $0.0$ & $0.0$ & $0.0$ \\
\midrule
InforMARL-Lagrangian ($0.5$) & Safe Rate & $100.0\pm0.0$ & $99.7\pm0.2$ & $99.4\pm0.4$ & $98.1\pm1.0$ & $86.4\pm10.4$ & $45.8\pm17.0$ \\
 & Reach Rate & $99.3\pm0.2$ & $96.7\pm0.6$ & $90.2\pm0.6$ & $76.5\pm0.7$ & $54.2\pm0.7$ & $30.4\pm1.0$ \\
 & Team Success & $96.9\pm0.0$ & $61.5\pm3.9$ & $1.0\pm1.5$ & $0.0\pm0.0$ & $0.0\pm0.0$ & $0.0\pm0.0$ \\
\midrule
InforMARL-Lagrangian ($0.1$) & Safe Rate & $86.7$ & $71.5$ & $49.8$ & $26.9$ & $8.9$ & $2.6$ \\
 & Reach Rate & $100.0$ & $100.0$ & $100.0$ & $100.0$ & $100.0$ & $100.0$ \\
 & Team Success & $53.1$ & $3.1$ & $0.0$ & $0.0$ & $0.0$ & $0.0$ \\
\midrule
InforMARL-Lagrangian ($2.0$) & Safe Rate & $100.0$ & $100.0$ & $100.0$ & $99.9$ & $97.4$ & $62.4$ \\
 & Reach Rate & $99.2$ & $96.9$ & $90.5$ & $74.9$ & $46.9$ & $17.7$ \\
 & Team Success & $93.8$ & $59.4$ & $0.0$ & $0.0$ & $0.0$ & $0.0$ \\
\midrule
GCBF+ & Safe Rate & $100.0$ & $100.0$ & $100.0$ & $100.0$ & $100.0$ & $100.0$ \\
 & Reach Rate & $100.0$ & $100.0$ & $100.0$ & $100.0$ & $99.7$ & $99.3$ \\
 & Team Success & $100.0$ & $100.0$ & $100.0$ & $100.0$ & $68.8$ & $21.9$ \\
\midrule
ORCA & Safe Rate & $100.0$ & $100.0$ & $100.0$ & $100.0$ & $100.0$ & $100.0$ \\
 & Reach Rate & $100.0$ & $100.0$ & $98.7$ & $98.3$ & $95.6$ & $82.9$ \\
 & Team Success & $100.0$ & $100.0$ & $84.4$ & $65.6$ & $9.4$ & $0.0$ \\
\bottomrule
\end{tabular}
\end{table*}

\section{Webots Physics-Based Validation Setup}
\label{app:webots}

The physics-based validation in Section~\ref{sec:webots} is built in Webots~R2025a using $N=8$
official Festo Robotino~3 omnidirectional mobile robots with a collision chassis diameter of
$0.453\text{ m}$ operating among $8$ rectangular obstacles. To accommodate full-size Robotino~3 chassis
while preserving identical velocity units, the $4\text{ m}\times 4\text{ m}$ double-integrator benchmark
arena is uniformly scaled $5\times$ to $20\text{ m}\times 20\text{ m}$, and the control period is
proportionally scaled from $30\text{ ms}$ to $150\text{ ms}$. Webots advances rigid-body inertia,
wheel--floor contact, and motor dynamics at a $10\text{ ms}$ physics step with a wheel motor acceleration
limit of $25\text{ rad/s}^2$.

The double-integrator FSC-PPO policy is deployed \emph{zero-shot} without retraining or fine-tuning. At
each control step, each robot reads its native $360^\circ$, $32$-beam onboard Webots LiDAR for obstacle
sensing together with Supervisor ground-truth team poses and velocities, computes a safe planar target
velocity capped at $1\text{ m/s}$, and tracks it through a low-level velocity-feedback controller and
three-wheel omnidirectional inverse kinematics. Both FSC-PPO and ORCA are evaluated under the same
physical interface on the first $128$ scenarios of the main benchmark panel, with $1024$ control steps
per episode. Collisions are determined directly by Webots' rigid-body contact detection, counting
robot--robot and robot--obstacle physical contacts while excluding floor contacts.

\clearpage
\bibliographystyle{IEEEtran}
\bibliography{references}

\end{document}